\documentclass[pdflatex,sn-basic,Numbered]{sn-jnl}

\usepackage{graphicx}
\usepackage{amsmath,amssymb,amsfonts}
\usepackage{dsfont} \newcommand{\mathbbm}[1]{\mathds{#1}}
\usepackage{array}
\usepackage{booktabs}
\usepackage{longtable}
\usepackage{tikz}
\hypersetup{hypertexnames=false}
\usetikzlibrary{shapes.geometric, calc, arrows.meta, positioning, fit, decorations.pathreplacing}
\usepackage[title]{appendix}
\usepackage[activate=alltext]{microtype}

\makeatletter
\def\LT@makecaption#1#2#3{%
  \LT@mcol\LT@cols c{\hbox to\z@{\hss\parbox[t]\LTcapwidth{%
    \tablecaptionfont\raggedright#1{#2\hskip2mm}#3\vphantom{y}\par\vskip\belowcaptionskip}\hss}}}
\makeatother
\newcommand{\figlabel}{\fontsize{9}{10.8}\selectfont}
\newcommand{\figsmall}{\fontsize{8.5}{10.2}\selectfont}

\begin{document}

\title[Biological Realism in Spiking Neural Networks]{Biological Realism in Spiking Neural Networks: Receptive Fields, Reward-Modulated Plasticity, and Prediction Reliability}

\author*[1]{\fnm{Andreas} \sur{Massey}}\email{andreas.lie.massey@nmbu.no}
\author[2]{\fnm{Domantas} \sur{Sakalys}}
\author[2]{\fnm{Torbj{\o}rn Vefferstad} \sur{Ness}}
\author[1]{\fnm{Gaute} \sur{Einevoll}}
\author[1]{\fnm{Aliaksandr} \sur{Hubin}}

\affil*[1]{\orgname{Norwegian University of Life Sciences}, \orgaddress{\city{{\AA}s}, \country{Norway}}}
\affil[2]{\orgname{University of Oslo}, \orgaddress{\city{Oslo}, \country{Norway}}}

\abstract{Spiking neural networks (SNNs) are often motivated by their biological realism, yet whether a given realistic feature improves predictive performance is usually assumed rather than tested. We test two such features, network connectivity and the learning rule, on four image datasets (MNIST, KMNIST, FMNIST, and notMNIST). For connectivity, we compare elongated, oriented receptive fields (RFs), modeled on neurons in the primary visual cortex, with random connections. In an unsupervised network that learns without labels, RFs outperform random connections on every dataset, but none of the learning rules we tested improves on the same RF network with learning switched off (\textit{frozen} weights). In a supervised network, where a reward signal guides learning in class-specific groups of neurons, plasticity improves on frozen weights on every dataset, although RFs now outperform random connections only on the two handwritten datasets. A classifier used in practice must also recognize when its predictions should not be trusted, and an SNN already computes the signals needed for this, the spike counts of its neurons and the confidence of its output, yet these signals are rarely used to decide whether to answer. We therefore test whether the supervised network can use them: abstaining on the tenth of the images it is least confident about raises its MNIST accuracy from $94.6\%$ to $98.1\%$, and scores computed from its hidden activity reject images from datasets it was never trained on better than its output confidence on average, although a detector on the raw pixels outperforms both.}


\maketitle

\section{Introduction}
Spiking neural networks (SNNs) encode information in the timing and distribution of discrete spikes and are commonly motivated by their biological realism \citep{maass_networks_1997}, on the premise that mechanisms closer to those of the cortex will yield more efficient computation, particularly on neuromorphic hardware \citep{davies_loihi_2018}. The relationship between biological realism and performance is less clear, however, and the answer appears to depend on which aspect of biology is being mimicked. At the level of the neuron, the added fidelity of spiking and multi-compartment models over the artificial rate neuron trained with backpropagation \citep{rumelhart_learning_1986,izhikevich_which_2004} has not yet translated cleanly into added accuracy. Biological realism is not limited to the single neuron, however: the brain also differs from artificial networks in how its neurons are wired before learning begins, which has been proposed as a key source of its ability to generalize \citep{sinz_engineering_2019,zador_critique_2019}, and in how its synapses change using only locally available signals. We therefore study these two aspects, the weight connectivity of the network and its learning rules. A network that generalizes broadly should also recognize when an input lies outside what it has learned, since a network can produce a confident output on input it has never encountered \citep{ellingsen_outlier_2024}. Detecting such input and abstaining on uncertain predictions have long been standard practice for artificial neural networks \citep{hendrycks_baseline_2018, lee_simple_2018}, but remain comparatively rare for SNNs \citep{sun_efficient_2023, martinez-seras_novel_2023}; we therefore also ask whether a network built along these lines can recognize when its predictions should not be trusted.

\subsection{Weight connectivity}
\begin{figure}[ht]
    \centering
    \includegraphics[width=0.7\linewidth]{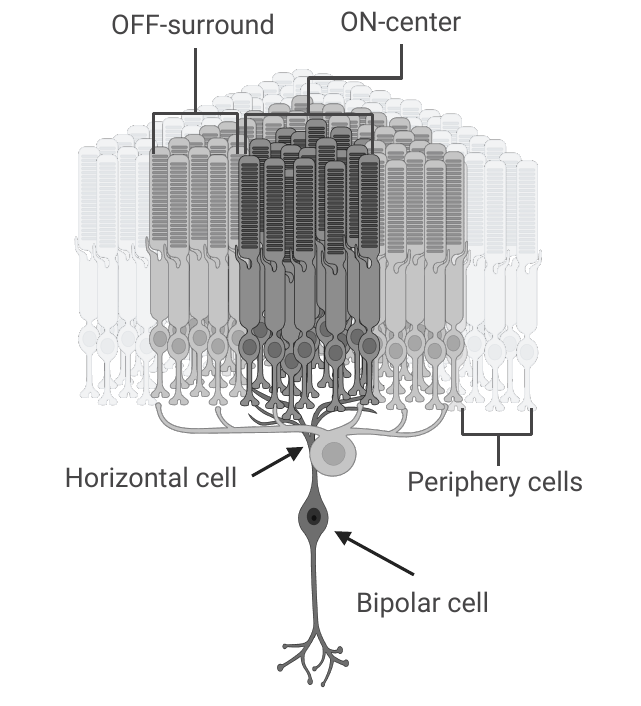}
    \caption{Center--surround receptive field (RF) of a retinal bipolar cell. Photoreceptors in the RF center (dark gray) connect to the bipolar cell directly, whereas those in the surround (mid gray) reach it through a horizontal cell, which reverses the central effect, and photoreceptors outside the RF (light gray) do not affect it. Light in the center therefore excites this cell and light in the surround suppresses it (ON-center/OFF-surround), and OFF-center cells have the reverse arrangement (OFF-center/ON-surround). Adapted from Figure~9.26a of \citet{bear_neuroscience_2016}. Created in BioRender. Massey, A. (2026) \url{https://www.biorender.com/xkkpjn0}.}
    \label{fig:on_off_RF}
\end{figure}

Several authors argue that artificial networks will need more biologically inspired structure to generalize as broadly as the mammalian brain \citep{sinz_engineering_2019,zador_critique_2019}. Animals do not learn from a blank slate: much of their behavior rests on circuitry that is in place before learning begins, specified by a genome far too small to encode every connection and therefore limited to compact wiring rules, which \citet{zador_critique_2019} argues act as a strong inductive bias that artificial networks should likewise exploit. In the visual system, the clearest example of such structure is the receptive field (RF), the region of the visual field in which a stimulus changes a neuron’s firing \citep{hubel_receptive_1959}. In the retina and the lateral geniculate nucleus, RFs are approximately circular and divided into a center and a surrounding ring that act in opposition (\textit{center--surround}): an ON-center cell is excited by light in its center and suppressed by light in its surround (ON-center/OFF-surround), and an OFF-center cell has the reverse arrangement, so both respond most strongly to a local difference in light rather than to uniform illumination (Figure~\ref{fig:on_off_RF}). Simple cells in primary visual cortex (V1) instead have oriented RFs \citep{hubel_receptive_1962}: each field consists of elongated, parallel ON and OFF subregions, where light on an ON subregion increases the cell’s firing and light on an OFF subregion suppresses it, so that the cell responds most strongly to an edge or bar at one particular orientation \citep{hubel_receptive_1962}. The same shape emerges from statistics alone, as sparse codes learned from natural images converge to localized, oriented, bandpass filters \citep{olshausen_emergence_1996}. Thus, an oriented field is both a biological observation and a statistically motivated distribution of weights over the input; we implement fields with only an ON region, without an opposing OFF surround, and discuss this simplification in Section~\ref{sec:dis:lim}.

Often in SNNs, spatial structure has entered the input as a fixed filtering stage in front of the plastic layers, using Gabor filters \citep{masquelier_unsupervised_2007} or difference-of-Gaussians followed by convolutional layers trained with spike-timing-dependent plasticity (STDP) \citep{kheradpisheh_stdp-based_2018} or reward-modulated STDP (R-STDP) \citep{mozafari_bio-inspired_2019}; as local connectivity without weight sharing, in which each neuron learns its weights from its own patch of the image \citep{saunders_locally_2019}; and as spatio-temporal RFs derived from first principles that are covariant under transformations of the input \citep{pedersen_covariant_2025}. In addition, \citet{illing_biologically_2019} found that restricting each hidden neuron to a local patch of the image improved accuracy by a large margin for every biologically plausible method they tested, both when the hidden weights were fixed, as random projections or Gabor filters of random orientation, phase, and size, and when they were learned with local unsupervised rules (principal and independent component analysis, and sparse coding); in all of these networks, only the readout was trained with a supervised signal. Outside SNNs, convolutional networks share one set of square, axis-aligned kernels across all positions and must learn orientation selectivity \citep{lecun_gradient-based_1998}, whereas RFs sampled individually for each neuron from V1-like distributions have served as fixed features and as the initialization for gradient-based training \citep{pandey_structured_2022}. In all of these approaches the fields are fixed, shared across positions, learned from unstructured patches, or trained by gradient descent, so it remains open whether oriented fields defined individually for each neuron and refined by local plasticity improve an SNN over random connectivity.

\subsection{Learning rules}
Weight connectivity determines where each neuron samples the image, but the learning rule determines what the neuron learns there. Often, biological realism and performance pull in opposite directions: Backpropagation reaches the highest accuracy but relies on error signals that are not available locally at each synapse \citep{lillicrap_backpropagation_2020}; STDP and related unsupervised rules are local, but on MNIST they perform comparably to untrained random weights \citep{illing_biologically_2019}, and they extract any recurring feature of the input, regardless of whether the feature distinguishes the classes \citep{mozafari_first-spike-based_2018}. Three-factor rules occupy the middle ground: they keep the update local but gate a Hebbian eligibility with a neuromodulatory signal such as dopamine, so that a synapse changes only when the outcome it contributed to is rewarded or punished \citep{fremaux_neuromodulated_2015}.

In classification tasks, the neuromodulatory signal is commonly delivered per neuron by assigning neurons to classes: R-STDP rewards neurons whose class matches the input and punishes the rest \citep{mozafari_first-spike-based_2018}, and \citet{goupy_neuronal_2024} assign a small group of neurons to each class and train each group with supervised STDP. In both cases, the class-assigned neurons form the final layer and provide the decision directly. An alternative keeps the representation separate from the decision and trains a readout on the network's activity with a local rule, as in liquid state machines \citep{maass_real-time_2002} and in the shallow networks of \citet{illing_biologically_2019}.

\subsection{Prediction reliability}
Regardless of their degree of biological realism, SNNs classify each input with some uncertainty, yet this uncertainty is rarely used to decide whether the network should answer or abstain. Where it has been estimated, the networks were mostly trained with gradient-based or Bayesian methods: Monte Carlo dropout \citep{sun_efficient_2023} and Bayesian learning rules \citep{skatchkovsky_bayesian_2022} estimate predictive uncertainty, conformal prediction provides reliability guarantees for SNN classifiers \citep{chen_knowing_2025}, and out-of-distribution detectors characterize the spike counts of hidden layers to flag atypical input \citep{martinez-seras_novel_2023}. SNNs trained with local plasticity, such as the rules discussed above, have instead been studied as models of how cortical circuits signal novelty \citep{schulz_generation_2021}, and to our knowledge not as classifiers that use such signals to abstain or reject unfamiliar input.

\subsection{This work}
In this study, we explore two questions: does spatially structured connectivity help an SNN classify, and can the resulting network recognize when its predictions are likely to be wrong? We hypothesize that oriented RFs, defined individually for each excitatory neuron and refined by plasticity, improve classification over random connectivity of matched input drive. We test this in two SNNs that differ in what the learning rule knows about the task: an unsupervised recurrent network trained with trace-based \citep{diehl_unsupervised_2015}, inhibitory \citep{vogels_inhibitory_2011}, and triplet STDP \citep{pfister_triplets_2006}, which receives no information about the task, and a supervised network in which the excitatory hidden neurons are split into \textit{populations}, sets of neurons each assigned to one class, with input weights trained by a dopamine-inspired reward-modulated Hebbian (R-Hebb) rule, which does receive information about the task. In both networks, a control with \textit{frozen} weights, held at their initial values while only the readout is trained, isolates the contribution of plasticity.

The supervised network combines components that have so far been used separately: oriented RFs defined individually for each neuron, as in the fixed Gabor fields of \citet{illing_biologically_2019}, but refined by plasticity; populations trained by reward modulation, as in \citet{mozafari_first-spike-based_2018}, but placed in a hidden layer; and a readout trained online on the activity of all excitatory neurons, as in \citet{maass_real-time_2002}. To our knowledge, this combination has not been studied before, and it allows us to test how spatially structured connectivity interacts with a learning rule that receives information about the task.

The supervised network also lets us address the gap in uncertainty estimation for SNNs trained with local plasticity. The predictive entropy (PE) of its readout measures the network's confidence, which we use to abstain on predictions it is likely to get wrong. Unfamiliar input can still produce a confident output \citep{ellingsen_outlier_2024}, so we also derive scores from the network's excitatory activity and test how well they reject input from datasets the network was never trained on. We compare these scores with a detector that operates only on the raw pixels.

\section{Methods}
We first describe the spiking neuron used throughout both networks, and then how each network is set up, including the two types of input connectivity we compare. Finally, we describe the learning rules that train each network.

\subsection{Neuron}
Hidden-layer neurons follow leaky integrate-and-fire (LIF) dynamics \citep{stein_frequency_1967}, integrating synaptic currents, with the membrane potential kept within $[U_{\min}, U_{\max}]$, bounds that approximate the reversal potential and the action-potential peak:
\begin{equation}
    \tau_m^\Psi \frac{dU_j(t)}{dt} = -\left(U_j(t) - U_{\text{rest}}\right) + R_m I_j^{\text{syn}}(t),
    \label{eq:lif}
\end{equation}
where $t$ is time, which runs from $t = 0$ at the start of training to $T_{\text{train}}$ at its end, $U_j(t)$ is the membrane potential of postsynaptic neuron $j$, $\tau_m^\Psi$ is the membrane time constant of neuron type $\Psi \in \{\text{excitatory}, \text{inhibitory}\}$, $R_m$ is the membrane resistance, and $U_{\text{rest}}$ is the resting potential. The synaptic current $I_j^{\text{syn}}(t)$ integrates incoming spikes from presynaptic neurons $i$ and decays with the synaptic time constant $\tau_{\text{syn}}^\Psi$:
\begin{equation}
    \tau_{\text{syn}}^\Psi \frac{dI_j^{\text{syn}}(t)}{dt} = -I_j^{\text{syn}}(t) + \sum_i w_{ij}(t)\, S_i(t),
    \label{eq:synaptic_current}
\end{equation}
where $w_{ij}(t)$ is the synaptic weight from presynaptic neuron $i$ to postsynaptic neuron $j$, and $S_i(t) = \sum_f \delta(t - t_i^f)$ is the spike train of neuron $i$, with $t_i^f$ the times at which it spikes.

Neuron $j$ emits a spike whenever its membrane potential exceeds its adaptive threshold, $U_j(t) > U_{\text{th}}^j(t)$, after which the membrane potential is reset to $U_{\text{reset}}$. To prevent runaway firing, the threshold is the sum of a baseline value $U_{\text{th}}^0$ and an adaptation variable $a_j(t)$ \citep{massey_sleep-based_2026}:
\begin{equation}
    U_{\text{th}}^j(t) = U_{\text{th}}^0 + a_j(t), \qquad
    \frac{da_j(t)}{dt} = -\frac{a_j(t)}{\tau_{\text{th}}} + \vartheta\, S_j(t),
    \label{eq:adaptive_threshold}
\end{equation}
so that $a_j(t)$ decays toward zero with time constant $\tau_{\text{th}}$ and increases by $\vartheta$ at each spike of neuron $j$.

We refer to the presentation of a single image, which lasts $T_{\text{image}} = 350$\,ms, as a \textit{trial}, and simulate these dynamics with the forward Euler method at a time step of $\Delta t = 1$\,ms. Trials follow one another without resetting the network state, so that $t$ runs continuously through training, each trial occupies an interval of length $T_{\text{image}}$, and training on $N_{\text{train}}$ images for $E$ epochs ends at $T_{\text{train}} = E\,N_{\text{train}}\,T_{\text{image}}$.

\subsection{Network}
We compare two SNN models. The first is an unsupervised recurrent three-layer network based on \citet{massey_sleep-based_2026, massey_exploring_2026, diehl_unsupervised_2015} illustrated in Figure~\ref{fig:met:unsup_arch}. The second is a supervised SNN model built around a learning rule that receives information about the task through a reward signal. This signal requires each excitatory neuron to belong to a class, so we extend the single labeled neurons of \citet{diehl_unsupervised_2015} to a \textit{population} of neurons per class. Each population has its own inhibitory neurons, which implement winner-take-all competition \citep{maass_computational_2000} within it; together, the excitatory and inhibitory layers form the \textit{hidden layer}, and the readout neuron of each class receives input from every population (Figure~\ref{fig:met:sup_arch}).

\subsubsection{Architecture}
\label{sec:met:arch}
\begin{figure}[ht]
\centering
\begin{tikzpicture}[scale=0.7, line width=1.0pt, font=\figlabel]

\draw (0, 0) rectangle (3, 1.5) node[midway, align=center] {Input\\ $N_{\text{in}} = 784$};

\draw (5, 0) rectangle (8, 1.5) node[midway, align=center] {Excitatory\\ $N_{\text{exc}}=1024$};

\draw[fill=black!7] (10, 0) rectangle (13, 1.5) node[midway, align=center] {Inhibitory\\ $N_{\text{inh}} = 1024$};

\draw[->, line width=1.0pt, dashed] (3, 0.75) -- (5, 0.75) node[midway, above, yshift=0.15cm] {};
\draw[->, line width=1.0pt] (8, 0.75) -- (10, 0.75) node[midway, above, yshift=0.15cm]{};

\draw[->, line width=1.0pt, dashed] (6, 1.5) .. controls (6, 2.3) and (7, 2.3) .. (7, 1.5) node[midway, above, yshift=0.2cm] {};

\draw[->, line width=1.0pt] (11.5, 0) .. controls (11.5, -1.5) and (6.5, -1.5) .. (6.5, 0) node[midway, below, yshift=-0.3cm] {};

\begin{scope}[font=\figsmall]
\draw[->, line width=0.8pt, dashed] (0, 3.2) -- (0.8, 3.2) 
    node[right] {Dynamic};
\draw[->, line width=0.8pt] (0, 2.75) -- (0.8, 2.75) 
    node[right] {Static};
\end{scope}
\end{tikzpicture}
\caption{Architecture of the unsupervised three-layer SNN. Input-to-excitatory and
recurrent excitatory connections have plastic weights (dashed lines), while inhibitory weights are static (solid lines): each excitatory neuron drives one dedicated inhibitory neuron, which
inhibits all other excitatory neurons.}
\label{fig:met:unsup_arch}
\end{figure}
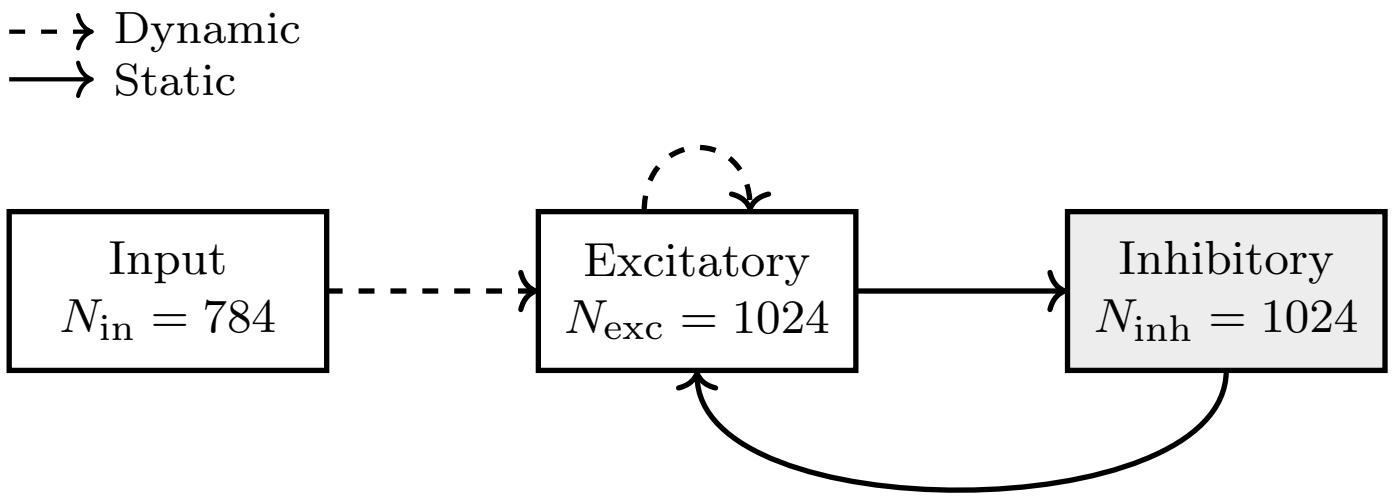

\textit{Unsupervised model.} The unsupervised three-layer model uses a rate-encoded input layer ($N_{\text{in}}=784$),
a recurrent excitatory layer ($N_{\text{exc}}=1024$), and an inhibitory layer
($N_{\text{inh}}=1024$); see Figure~\ref{fig:met:unsup_arch}.
Input-to-excitatory and excitatory-to-excitatory connections have connectivity
probability $\rho_{\text{in}\to\text{exc}}$ and $\rho_{\text{exc}\to\text{exc}}$ with equal density for both RFs and random connectivity, and both are plastic. The inhibitory connections are static;
with soft winner-take-all mechanics: each excitatory neuron projects to exactly
one dedicated inhibitory neuron ($\rho_{\text{exc}\to\text{inh}}\approx0.1\%$), which in turn
inhibits all other excitatory neurons ($\rho_{\text{inh}\to\text{exc}} \approx 99.9\%$).

\begin{figure}[ht]
\centering
\begin{tikzpicture}[font=\figlabel, line width=0.8pt, >=Latex,
  E/.style={draw, rounded corners=1.5pt, minimum width=25mm, minimum height=5.5mm},
  I/.style={draw, rounded corners=1.5pt, minimum width=25mm, minimum height=4.6mm,
            fill=black!7, font=\figsmall},
  O/.style={draw, rounded corners=1.5pt, minimum width=9mm, minimum height=5.5mm},
  key/.style={draw, rounded corners=1pt, minimum width=7mm, minimum height=3.8mm,
              inner sep=0, line width=0.6pt},
  n/.style={circle, draw, minimum size=3.8mm, inner sep=0, line width=0.6pt},
  pair/.style={->, >={Latex[length=1.2mm, width=1.4mm]}, line width=0.6pt},
  inh/.style={->, gray, >={Latex[length=1.1mm, width=1.2mm]}, line width=0.5pt},
  rhebb/.style={->, dash dot},
  delta/.style={->, dotted, line width=0.6pt, >={Latex[length=1.2mm, width=1.3mm]}}]

\foreach \k/\y in {1/1.725, 2/0, 10/-2.15}{
  \node[E] (e\k) at (0,\y)          {$N_{\text{exc}}^{\k} = 100$};
  \node[I] (i\k) at (0,{\y+0.85})   {$N_{\text{inh}}^{\k} = 100$};
  \draw[pair] ([xshift=-5mm]e\k.north) -- ([xshift=-5mm]i\k.south);
  \draw[pair] ([xshift=5mm]i\k.south)  -- ([xshift=5mm]e\k.north);
}
\node at (0,-0.57) {$\vdots$};

\foreach \k/\y in {1/0.9, 2/0, 10/-1.2}{
  \node[O] (o\k) at (2.9,\y) {$o_{\k}$};
}
\node at (2.9,-0.5) {$\vdots$};
\node[anchor=south] at (2.9,1.42) {Output};
\foreach \k in {1,2,10}{
  \foreach \j in {1,2,10}{ \draw[delta] (e\k.east) -- (o\j.west); }
}
\draw[decorate, decoration={brace, amplitude=4pt}, line width=0.6pt]
  (3.5,1.175) -- (3.5,-1.475)
  node[midway, right=6pt, font=\figsmall, align=left] {Class\\prediction};

\node[draw, rounded corners=1.5pt, minimum width=14mm, minimum height=8mm, align=center]
  (in) at (-3.1,0) {Input\\[1pt]$N_{\text{in}}=784$};
\foreach \k in {1,2,10}{ \draw[rhebb] (in.east) -- (e\k.west); }

\draw[dashed, gray, rounded corners=2pt] (-1.4,1.35) rectangle (1.4,2.95);
\draw[dashed, gray] (1.4,2.15) -- (3.9,2.15);
\draw[dashed, gray, rounded corners=2pt] (3.9,1.05) rectangle (7.6,3.25);
\node[font=\figsmall, anchor=north west] at (4.0,3.22) {Soft winner-take-all};

\foreach \i in {0,...,4}{
  \node[n]               (zE\i) at ({4.95+\i*0.48},1.55) {};
  \node[n, fill=black!7] (zI\i) at ({4.95+\i*0.48},2.55) {};
  \draw[pair] (zE\i) -- (zI\i);
}
\node at (7.3,1.55) {$\cdots$};
\node at (7.3,2.55) {$\cdots$};
\foreach \j in {0,1}{ \draw[inh] (zI2) to[bend left=16]  (zE\j); }
\foreach \j in {3,4}{ \draw[inh] (zI2) to[bend right=16] (zE\j); }
\node[font=\figsmall] at (4.4,1.55) {$N_{\text{exc}}^{1}$};
\node[font=\figsmall] at (4.4,2.55) {$N_{\text{inh}}^{1}$};

\begin{scope}[font=\figsmall, shift={(-5.3,3.1)}]
  \node[key, fill=black!7] at (0.35,0)     {};
  \node[right] at (0.7,0)     {Inhibitory layer};
  \node[key]               at (0.35,-0.42) {};
  \node[right] at (0.7,-0.42) {Excitatory layer};
  \draw[->, dash dot] (0,-0.84) -- (0.7,-0.84) node[right] {R-Hebb};
  \draw[->]           (0,-1.26) -- (0.7,-1.26) node[right] {Static};
  \draw[delta]        (0,-1.68) -- (0.7,-1.68) node[right] {Delta softmax};
\end{scope}
\end{tikzpicture}
\vspace{0.1mm}
\caption{Supervised four-layer SNN. The excitatory layer is split into $K$ populations $N_{\text{exc}}^{k}$, one per class, each with its own set of inhibitory neurons $N_{\text{inh}}^{k}$. Input weights are trained with R-Hebb, and the readout ($N_{\text{out}} = K$) receives input from all populations and is trained with a softmax delta rule.}
\label{fig:met:sup_arch}
\end{figure}
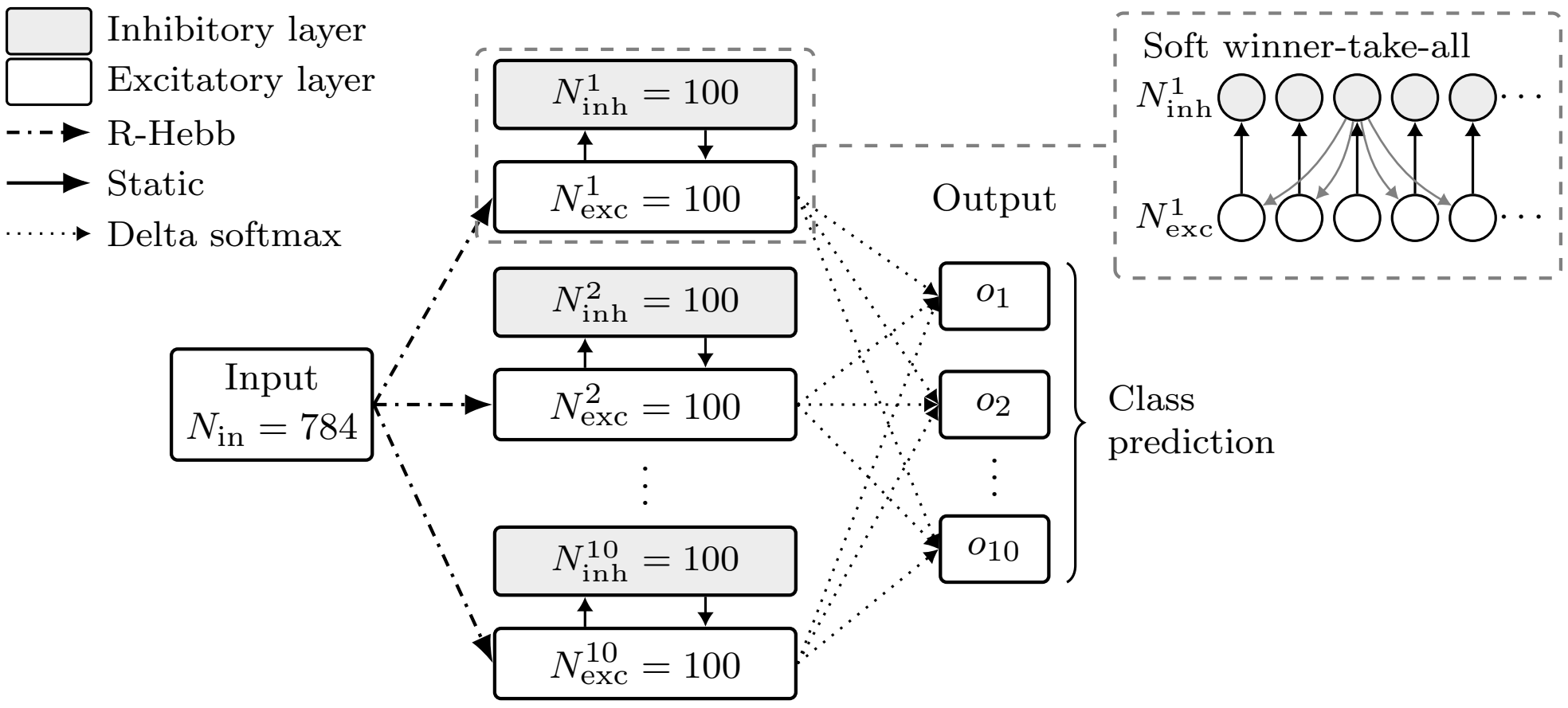

\textit{Supervised model.} The supervised model uses the same input layer ($N_{\text{in}} = 784$), followed by $K = 10$ populations of 100 excitatory neurons, each with its own 100 inhibitory neurons; see Figure~\ref{fig:met:sup_arch}. Each excitatory neuron maps to a single inhibitory neuron, which in turn inhibits all other excitatory neurons in its population. Finally, we add a fourth layer: the readout ($N_{\text{out}} = K$), in which each readout neuron $o_k$ receives weights from all excitatory populations. These weights initially pool only the population of class $k$ (one for its own neurons, zero for the rest), and learning then strengthens the neurons that predict class $k$ and weakens the rest, regardless of population (Section~\ref{sec:met:softmax_delta}). Because the readout is part of the network and learns during training, we measure accuracy directly from its output, rather than from a linear classifier fitted afterwards to the hidden activity, as in Experiment~1.

\subsubsection{Weight connectivity}
\label{sec:weight_conn}
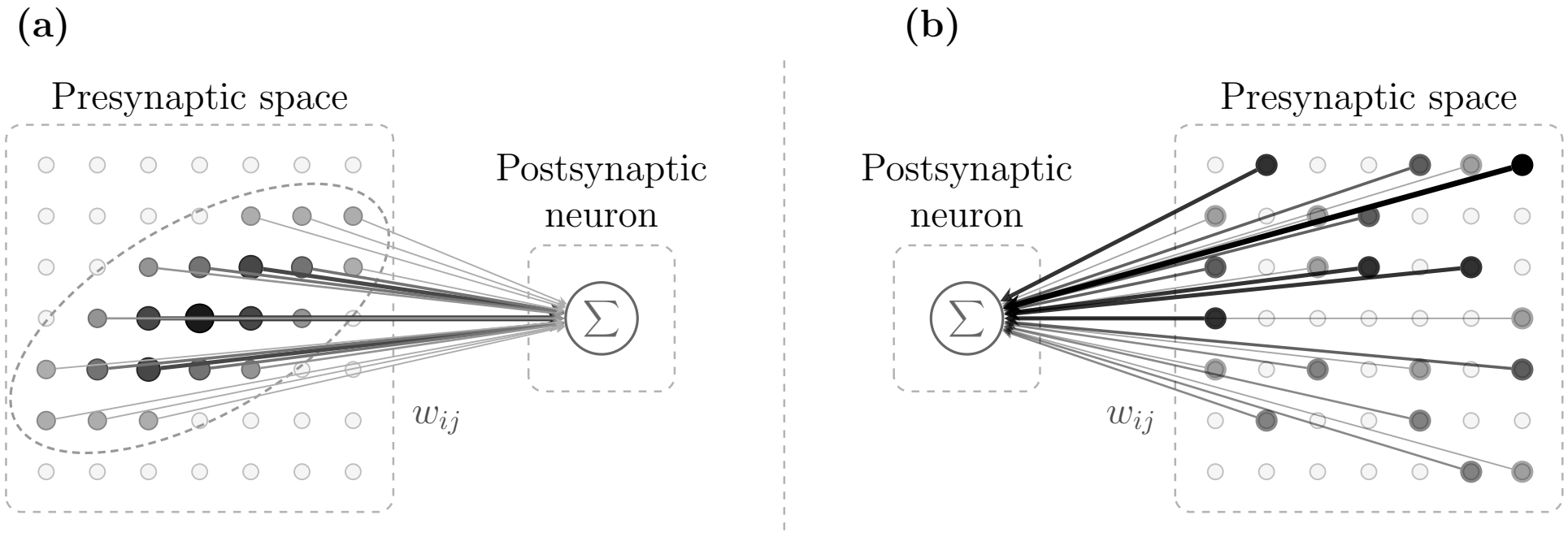
\begin{figure}[ht]
    \centering
    \def\LX{-8}\def\RX{8}\def\LP{-2.5}\def\RP{2.5}
    \def\figfont{\fontsize{15.1}{18.1}\selectfont}
    \colorlet{rfA}{black!90}\colorlet{rfAd}{black}
    \colorlet{rfB}{black!72}\colorlet{rfBd}{black!85}
    \colorlet{rfC}{black!55}\colorlet{rfCd}{black!70}
    \colorlet{rfD}{black!42}\colorlet{rfDd}{black!57}
    \colorlet{rfE}{black!32}\colorlet{rfEd}{black!47}
    \colorlet{rnd}{black}\colorlet{postC}{black!60}
    \resizebox{0.98\linewidth}{!}{%
    \begin{tikzpicture}[>=stealth, font=\figfont, line width=0.6pt,
      ghost/.style={circle, draw=black!25, fill=black!4, minimum size=6pt, inner sep=0pt},
      post/.style={circle, fill=white, minimum size=28pt, inner sep=0pt,
                   line width=1.0pt, font=\normalsize, draw=postC, text=postC}]
    \draw[dashed, gray!60, line width=0.8pt] (0,-2.9) -- (0,3.6);
    \node[anchor=south west, font=\figfont\bfseries] at (\LX-2.65,3.6) {(a)};
    \node[anchor=south west, font=\figfont\bfseries] at (\RP-1.0,3.6) {(b)};
    \draw[dashed, gray!60, rounded corners=6pt, line width=0.8pt]
      (\LP-1.0,-1.0) rectangle (\LP+1.0,1.0);
    \node[black, align=center] at (\LP,1.75) {Postsynaptic\\neuron};
    \node[post] (Pl) at (\LP,0) {$\displaystyle\sum$};
    \draw[dashed, gray!60, rounded corners=6pt, line width=0.8pt]
      (\RP-1.0,-1.0) rectangle (\RP+1.0,1.0);
    \node[black, align=center] at (\RP,1.75) {Postsynaptic\\neuron};
    \node[post] (Pr) at (\RP,0) {$\displaystyle\sum$};
    \foreach \x in {\LX,\RX}{
      \draw[dashed, gray!60, rounded corners=6pt, line width=0.8pt]
        (\x-2.65,-2.65) rectangle (\x+2.65,2.65);
      \node[black] at (\x,3.0) {Presynaptic space};
      \foreach \i in {-3,...,3}{\foreach \j in {-3,...,3}{
        \node[ghost] at (\i*0.7+\x,\j*0.7) {};}}}
    \draw[black!40, densely dashed, line width=1.0pt,
          rotate around={30:(\LX,0)}] (\LX,0) ellipse (2.89 and 1.32);
    \node[circle, draw=rfAd, fill=rfA, minimum size=11pt, inner sep=0pt] (c00) at (\LX,0) {};
    \foreach \a/\b in {-1/0,1/0,-1/-1,1/1}{
      \node[circle, draw=rfBd, fill=rfB, minimum size=9pt, inner sep=0pt] (r1\a\b) at (\a*0.7+\LX,\b*0.7) {};}
    \foreach \a/\b in {0/-1,0/1,-2/-1,2/1}{
      \node[circle, draw=rfCd, fill=rfC, minimum size=8pt, inner sep=0pt] (r2\a\b) at (\a*0.7+\LX,\b*0.7) {};}
    \foreach \a/\b in {-2/0,2/0,-1/1,1/-1}{
      \node[circle, draw=rfDd, fill=rfD, minimum size=7pt, inner sep=0pt] (r3\a\b) at (\a*0.7+\LX,\b*0.7) {};}
    \foreach \a/\b in {-2/-2,2/2,-1/-2,1/2,-3/-1,3/1,-3/-2,3/2}{
      \node[circle, draw=rfEd, fill=rfE, minimum size=7pt, inner sep=0pt] (r4\a\b) at (\a*0.7+\LX,\b*0.7) {};}
    \draw[->, line width=2.2pt, rfA] (c00) -- (Pl);
    \foreach \nd in {r1-10,r110,r1-1-1,r111}{\draw[->, line width=1.6pt, rfB] (\nd) -- (Pl);}
    \foreach \nd in {r20-1,r201,r2-2-1,r221}{\draw[->, line width=1.15pt, rfC] (\nd) -- (Pl);}
    \foreach \nd in {r3-20,r320,r3-11,r31-1}{\draw[->, line width=0.85pt, rfD] (\nd) -- (Pl);}
    \foreach \nd in {r4-2-2,r422,r4-1-2,r412,r4-3-1,r431,r4-3-2,r432}{
      \draw[->, line width=0.6pt, rfE] (\nd) -- (Pl);}
    \node[black!70] at ({(\LX+\LP)/2+0.5},-1.4) {$w_{ij}$};
    \foreach \lst/\op/\lw in {
        {3/3}/1.0/2.2pt,
        {-2/3,2/1,-3/0,0/1}/0.8/1.6pt,
        {-3/1,1/3,3/-1,0/2}/0.62/1.15pt,
        {-2/-2,2/-3,-1/-1,1/-2}/0.47/0.85pt,
        {-1/2,3/0,-3/2,2/3,-1/1,3/-3,-3/-1,1/-1}/0.35/0.6pt}{
      \foreach \i/\j in \lst{
        \node[circle, draw=rnd, fill=rnd, opacity=\op, minimum size=8pt, inner sep=0pt]
          (R\i x\j) at (\i*0.7+\RX,\j*0.7) {};
        \draw[->, line width=\lw, opacity=\op, rnd] (R\i x\j) -- (Pr);}}
    \node[black!70] at ({(\RX+\RP)/2-0.5},-1.4) {$w_{ij}$};
    \end{tikzpicture}}
    \caption{Two schematics of weight connectivity schemes. (a) Receptive field connectivity, where a single postsynaptic neuron receives input from a 2D Gaussian region of the presynaptic space. (b) Random connectivity, where weights are drawn randomly across the input space, regardless of spatial position.}
    \label{fig:met:RF_rand_comp}
\end{figure}

We compare two types of input connectivity (Figure~\ref{fig:met:RF_rand_comp}): random connectivity, the standard choice besides
all-to-all connectivity, and RFs, in which each excitatory neuron receives input from its own oriented region of the image. Structured input projections have been used before, but
as fixed encoders, both as shared weights \citep{kheradpisheh_stdp-based_2018,
mozafari_bio-inspired_2019, pedersen_covariant_2025} or per-neuron
\citep{illing_biologically_2019}. In our implementation, the fields are plastic.

\textit{Random connectivity.} Random connectivity consists of a randomized selector based on a wiring probability for both unsupervised and supervised models (see Appendix~\ref{sec:app:hyperparameters}) which masks weight connectivity into a binary array that is scaled by each layer's predefined weight density.

\textit{Receptive fields (RFs).} Each excitatory neuron receives input from an elongated, oriented patch of the image,
modeled as a two-dimensional Gaussian over pixel space whose length and width we tuned on MNIST (Table~\ref{tab:hparams}). The shape follows the simple
cells of primary visual cortex \citep{hubel_receptive_1962}, although our fields are
purely excitatory (ON-center) and have no inhibitory flanks (OFF-surround). We initialize the weight from input pixel $i$ at position $\mathbf{p}_i$ to excitatory neuron $j$ with RF center $\mathbf{m}_j$ as
\begin{equation}
    g_{ij} = \exp\!\left(-\tfrac{1}{2}\,d_{ij}^2\right)\,\mathbbm{1}\!\left[d_{ij} \leq 3\right],
\end{equation}
where the indicator $\mathbbm{1}[\cdot]$ truncates the field at three standard deviations along the ellipse, and $d_{ij}$ is the Mahalanobis distance of pixel $i$ from the RF center of neuron $j$, defined as
\begin{equation*}
    d_{ij}^2 = (\mathbf{p}_i-\mathbf{m}_j)^\top \Sigma_j^{-1}\,(\mathbf{p}_i-\mathbf{m}_j),
    \qquad
    \Sigma_j = Q(\theta_j)
    \begin{pmatrix} \sigma_x^2 & 0 \\ 0 & \sigma_y^2 \end{pmatrix}
    Q(\theta_j)^\top.
\end{equation*}
The rotation $Q(\theta_j)$ turns the ellipse to its preferred orientation, and $\sigma_x$ and $\sigma_y = \gamma\sigma_x$ set its length and width. Orientations are drawn from $n_\theta$ evenly spaced angles and assigned so that each tiles the whole input; in the supervised model, every population shares one regular grid of centers, inset by a margin $\xi$ from the image edges. Finally, we normalize the total input weight to each neuron to match the random connectivity.

\subsection{Learning}
The unsupervised model is trained with trace-based STDP (trace-STDP) \citep{diehl_unsupervised_2015}, and in the supervised model the input weights are trained with R-Hebb and the readout with a softmax delta rule. Each rule changes the weights only at the update times $t_n = n\,T_{\text{weight}}$, $n = 1, 2, \dots$, where the weight update interval $T_{\text{weight}}$ is $100$\,ms for trace-STDP and one trial, $T_{\text{weight}} = T_{\text{image}}$, for R-Hebb and the readout. Between two update times the weights stay constant, $w_{ij}(t) = w_{ij}(t_{n-1})$ for $t_{n-1} \leq t < t_n$, and at $t_n$ the rule adds the change $\Delta w_{ij}(t_n)$ that it computes from the activity up to that time,
\begin{equation}
    w_{ij}(t_n) = w_{ij}(t_{n-1}) + \Delta w_{ij}(t_n),
    \label{eq:weight_update}
\end{equation}
with $t_0 = 0$, so that training starts from the initial weights $w_{ij}(0)$. Each rule below therefore takes the weight it acts on at $t_{n-1}$ and the activity at $t_n$.

\subsubsection{Trace-STDP}
Based on \citet{diehl_unsupervised_2015}\footnote{The main difference between the current work and \citet{diehl_unsupervised_2015} is that the unsupervised model architecture uses a recurrent layer and current-based synapses.}, we train our unsupervised network with trace-based STDP, in which each presynaptic spike increases a trace $x^i_{\text{pre}}$, after which the trace decays exponentially with time constant $\tau_{\text{trace}}$. At every update time $t_n$, the rule computes the change
\begin{equation}
\label{eq:trace-STDP}
    \Delta w_{ij}(t_n) = \eta_{\text{hid}}\!\left(x^i_{\text{pre}}(t_n)-x_{\text{tar}}^l(t_n)\right)\left(w_{\max}^{\text{exc}}-w_{ij}(t_{n-1})\right)^\kappa,
\end{equation}
where $\eta_{\text{hid}}$ is the learning rate, $x_{\text{tar}}^l$ is a moving potentiation threshold for layer $l$, $w_{\max}^{\text{exc}}$ is the maximum weight, and $\kappa$ tapers the update magnitude as weights approach $w_{\max}^{\text{exc}}$; weights are clipped below at $w_{\min}^{\text{exc}}$. Synapses whose presynaptic trace exceeds $x_{\text{tar}}^l$ are potentiated, and those below it are depressed, which introduces local competition within each layer.

\subsubsection{Reward-modulated Hebbian rule (R-Hebb)}
In our supervised model, we train the input weights of the populations with the R-Hebb rule \citep{fremaux_neuromodulated_2015}, a three-factor rule that combines presynaptic and postsynaptic activity with a global modulatory reward signal. Unlike trace-STDP, R-Hebb is applied once per trial, at its end:
\begin{equation}
\label{eq:RHebb}
    \Delta w_{ij}(t_n) \;=\; \eta_{\text{hid}} \, M_j(t_n) \, e_{ij}(t_n) \, B\!\left(w_{ij}(t_{n-1})\right),
\end{equation}
where $i$ is the presynaptic unit, $j$ the postsynaptic unit, $\eta_{\text{hid}}$ the learning rate, $M_j$ the reward modulation that neuron $j$ receives in the trial, $e_{ij}$ the eligibility of the synapse, and $B$ a soft bound on the weight.

The modulation $M_j(t_n)$ is the reward of neuron $j$ in the trial that ends at $t_n$ minus the average reward across the excitatory layer,
\begin{equation}
  M_j(t_n) = R_j(t_n) - \bar{R},
  \qquad
  \bar{R} = \zeta(+1) + (1-\zeta)(-1) = 2\zeta - 1,
\end{equation}
where each excitatory neuron receives $R_j(t_n) = +1$ if its class $k_j$ matches the label $y(t_n)$ of the presented image and $R_j(t_n) = -1$ otherwise, and $\zeta = N_{\text{exc}}^{k} / N_{\text{exc}}$ is the share of the excitatory layer that belongs to the target population, which equals $1/K$ in every trial because the $K$ populations are of equal size.  Because only one of the $K$ populations is the target, most neurons receive $-1$ in every trial; subtracting $\bar{R}$ makes the modulation sum to zero across the layer, so the reward signal itself does not push the input weights toward net depression.

The eligibility $e_{ij}$ is the product of the presynaptic and postsynaptic spike counts over the trial, so a synapse can only change when both of its neurons are active:
\begin{equation}
    e_{ij}(t_n) \;=\; \nu_i(t_n) \, \nu_j(t_n),
    \qquad
    \nu_i(t) = \int_{t - T_{\text{image}}}^{t} S_i(t')\,dt',
\end{equation}
where the integration variable $t'$ runs over the trial, from its start at $t - T_{\text{image}}$ to its end at $t$, so that $\nu_i(t)$ is the number of spikes that neuron $i$ fires during the trial that ends at $t$.

Lastly, weight-dependent soft bounds $B(w_{ij})$ attenuate the updates near the weight limits, damping potentiation toward $w_{\max}^{\text{exc}}$ and depression toward $w_{\min}^{\text{exc}}$. Unlike in trace-STDP, which tapers only toward $w_{\max}^{\text{exc}}$, the bound is two-sided, and the exponent $\kappa$ sets how sharply it engages:
\begin{equation}
    B\!\left(w_{ij}(t_{n-1})\right) \;=\;
    \begin{cases}
        \left(w_{\max}^{\text{exc}} - w_{ij}(t_{n-1})\right)^{\kappa} & \Delta w_{ij}(t_n) \geq 0, \\
        \left(w_{ij}(t_{n-1}) - w_{\min}^{\text{exc}}\right)^{\kappa} & \Delta w_{ij}(t_n) < 0.
    \end{cases}
\end{equation}

\subsubsection{Softmax delta rule}
\label{sec:met:softmax_delta}
The readout neurons are updated with a delta rule with all-to-all weights, where \textit{all} presynaptic neurons map to each readout neuron to learn positive and negative information. Like R-Hebb, the readout is updated once per trial, at its end, by
\begin{equation}
    \label{eq:delta_softmax}
        \Delta w_{ik}(t_n) = -\eta_{\text{out}}\, r_i(t_n)\, \epsilon_k(t_n),
\end{equation}
where $\eta_{\text{out}}$ is the readout learning rate and $r_i(t)$ is the normalized spike count of presynaptic excitatory neuron $i$ in the trial that ends at $t$,
\begin{equation}
\label{eq:r_softmax}
    r_{i}(t)=\frac{\nu_i(t)}{\max_{i'}\nu_{i'}(t)+10^{-9}},
\end{equation}
where the maximum runs over all excitatory neurons. Each readout neuron $k$ sums its normalized input, weighted by the readout weights in effect during the trial, into a drive $z_k(t) = \sum_i w_{ik}(t - T_{\text{image}})\, r_i(t)$, and the softmax over the $K$ drives gives the class probabilities
\begin{equation}
\label{eq:pj_softmax}
    p_{k}(t)=\frac{\exp\left(z_k(t)\right)}{\sum_{k'=1}^{K}\exp\left(z_{k'}(t)\right)}.
\end{equation}
The error term $\epsilon_k(t) = p_k(t) - \mathbbm{1}[k = y(t)]$ compares each probability with the label $y(t)$ of the image presented in that trial, so the rule strengthens the weights to the readout neuron of the correct class and weakens the weights to all other readout neurons.

\subsection{Use of AI tools}
\label{sec:met:ai}
The first author used a large language model assistant (Claude, Anthropic \citep{anthropic_claude_2026}) as a coding and writing tool during this project. It wrote and refactored parts of the simulation and analysis code, including the scripts for the statistical models and figures, helped locate software errors, and drafted and revised passages of the manuscript. The research questions, hypotheses, model architectures, experimental conditions, choice of analyses, and interpretation of the results were decided by the authors. The authors reviewed every change to the code and the text, all reported results were produced by running the code and checked against its outputs, and the authors take full responsibility for the content of this article.

\section{Experiments}
We first describe the datasets, the overall experimental design, and the statistical analysis shared by all experiments. Each of the three experiments then follows with its own protocol and results.

\subsection{Data}
The models are trained on handwritten digits (MNIST) \citep{lecun_mnist_2010}, Zalando clothing items (Fashion-MNIST, FMNIST) \citep{xiao_fashion-mnist_2017}, letter glyphs (notMNIST) \citep{bulatov_notmnist_2011}, and cursive Japanese hiragana characters (Kuzushiji-MNIST, KMNIST) \citep{clanuwat_deep_2018}; see examples in Appendix~\ref{sec:app:data}. Each image is converted to grayscale and resized to $28 \times 28$, with pixel intensities $\chi \in [0, 1]$, and presented for one trial of $T_{\text{image}} = 350$\,ms. In each simulation step of $\Delta t = 1$\,ms, every input neuron spikes independently through a Bernoulli draw with success probability $p_\text{spike} = \chi\, f_{\max}\, \Delta t$, where $f_{\max} = 90$\,Hz. This sampling approximates a Poisson process \citep{dayan_spike-train_2001}. Dataset sizes and train/test ratios vary across datasets: for MNIST, FMNIST, and KMNIST, we draw $59{,}000$ training and $1{,}000$ validation images for tracking training progress, from the official training split, reshuffled for each seed, and test on the official $10{,}000$-image test split, which is therefore identical across seeds. Because notMNIST has no official split, we pool its $18{,}724$ images, draw a test set of $2{,}500$ images once and keep it for every seed, and draw $15{,}000$ training and $1{,}000$ validation images from the remainder anew for each seed; the remaining $224$ images are not used.

\subsection{Experimental design}
\begin{figure}[ht]
\centering
\begin{tikzpicture}[font=\figsmall, >=Latex,
  item/.style={draw, rounded corners=1.5pt, align=center, text width=36mm,
               inner sep=2.5pt, minimum height=7mm,
               execute at begin node={\hyphenpenalty=10000}},
  note/.style={font=\figsmall\itshape, align=center, text width=36mm,
               execute at begin node={\hyphenpenalty=10000}},
  stage/.style={draw, dashed, rounded corners=3pt, inner sep=1.2mm},
  arr/.style={->, thick}]

\node[item, anchor=north] (a1) at (0,0) {{\figlabel\bfseries RF vs.\ random}\\under trace-STDP};
\node[item, below=1.2mm of a1] (a2) {{\figlabel\bfseries Mechanism ablations}\\$-$Recurrence, $-$Inhibition};
\node[item, below=1.2mm of a2] (a3) {{\figlabel\bfseries Plasticity rules}\\Triplet, $+$iSTDP};
\node[item, below=1.2mm of a3] (a0) {{\figlabel\bfseries Frozen RF weights}};
\node[note, below=1.2mm of a0] (a4) {linear classifier\\five seeds; GLM};
\node[stage, fit=(a1)(a4), label={[align=center]above:{{\figsmall\color{black!70} Experiment 1}\\{\figlabel\bfseries Unsupervised model}}}] (P1) {};

\node[item, anchor=north] (b1) at (4.45,0) {{\figlabel\bfseries RF vs.\ random}\\under R-Hebb};
\node[item, below=1.2mm of b1] (b0) {{\figlabel\bfseries Frozen RF weights}};
\node[note, below=1.2mm of b0] (b2) {learned readout\\five seeds; GLM};
\node[stage, fit=(b1)(b2), label={[align=center]above:{{\figsmall\color{black!70} Experiment 2}\\{\figlabel\bfseries Supervised model}}}] (P2) {};

\node[item, anchor=north] (c1) at (8.9,0) {{\figlabel\bfseries Selective prediction}\\abstain on high predictive entropy};
\node[item, below=1.2mm of c1] (c2) {{\figlabel\bfseries OOD rejection}\\MNIST-trained; KMNIST,\\notMNIST, FMNIST};
\node[note, below=1.2mm of c2] (c3) {predictive entropy,\\coverage, AUROC;\\Mahalanobis, population entropy\\descriptive; five seeds};
\node[stage, fit=(c1)(c3), label={[align=center]above:{{\figsmall\color{black!70} Experiment 3}\\{\figlabel\bfseries Uncertainty}}}] (P3) {};

\draw[arr] (P1.east |- a1) -- (P2.west |- a1);
\draw[arr] (P2.east |- b1) -- (P3.west |- b1);
\end{tikzpicture}
\caption{Experimental design. Experiment~1 compares the unsupervised model under trace-STDP (\textit{Default}) with frozen receptive field weights, two further plasticity rules, and two mechanism ablations, and compares RFs with random connectivity under trace-STDP. Experiment~2 repeats that comparison in the supervised model under R-Hebb, with frozen weights as an additional condition. Experiment~3 evaluates the trained RF + R-Hebb model for selective prediction and out-of-distribution (OOD) rejection, against a pixel-based detector that uses no network. Arrows mark what each experiment carries forward. The area under the receiver operating characteristic curve (AUROC) measures how well a score separates two groups of images.}
\label{fig:exp_design}
\end{figure}
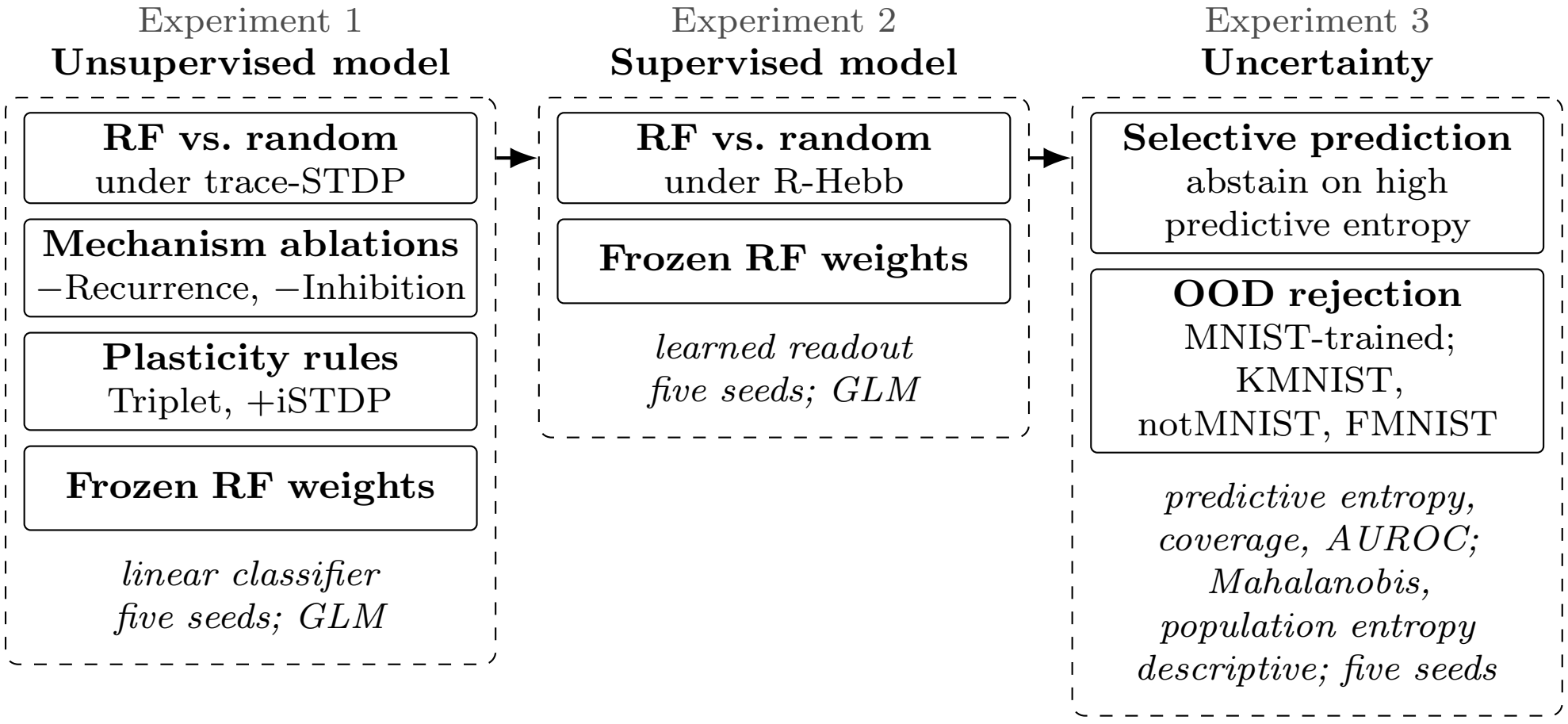

We organize the experiments as three studies (Figure~\ref{fig:exp_design}): the ablations of the unsupervised model in Experiment~1 inform the design of the supervised model in Experiment~2, and Experiment~3 examines the trained supervised model. Experiment~1 compares oriented RFs against random connectivity of
matched input drive in the unsupervised model, and ablates its plasticity rules and recurrent mechanisms against its default configuration, \textit{Default}. Because no unsupervised rule improves on frozen weights, Experiment~2 repeats the comparison in the supervised
model trained with R-Hebb, which receives information about the task. Experiment~3 then
asks whether the trained supervised model can recognize when it should not answer, both
by abstaining on its least confident predictions and by rejecting input from datasets it was never trained on. We treat Experiments~1 and~2 as separate studies and compare the two models in Section~\ref{sec:dis:models}. 

\subsection{Statistical analysis}
To quantify each ablation (Experiment~1) and to test the contribution of the spatial weight
structure, RFs against random connectivity (Experiments~1 and~2), we fit
beta-binomial generalized linear models (GLMs) to the test-set classification counts with the R-package \texttt{glmmTMB} \citep{brooks_glmmtmb_2017}.
Each test item is a Bernoulli outcome, correct or incorrect, so the number of correct items in a run follows a binomial distribution whose variance depends on the test-set size; equal accuracies therefore carry unequal certainty when
test sets differ, from $2{,}500$ items for notMNIST to $10{,}000$ for the MNIST family. The beta component lets the success probability itself vary between runs, absorbing overdispersion,
that is, run-to-run variation beyond what binomial sampling alone predicts. The model contains fixed effects only, so the five seeds of each condition enter as independent replicates. We report the Wald $p$-value of each coefficient. 

Writing $c_i$ for the number of correctly classified test items out of $n_i$ in run $i$, both experiments use the specification
\begin{align}
c_i &\sim \mathrm{BetaBinomial}\!\left(n_i,\, \mu_i,\, \phi\right),
  \label{eq:glm_lik}\\
\operatorname{logit}\!\left(\mu_i\right)
&= \beta_0 + \sum_{m=1}^{M} \beta_m\, x_{im},
  \label{eq:glm_lin}
\end{align}
where $x_{im} = 1$ if run $i$ has the configuration, dataset, or combination that $\beta_m$ represents (listed in Tables~\ref{tab:glm_phase1} and~\ref{tab:glm_phase2}), and $\phi$ is a dispersion parameter shared across datasets. Both GLMs are coded relative to the default configuration of each experiment on MNIST (\textit{Default} in Experiment~1 and \textit{RF} in Experiment~2), which we call the \textit{reference}. The intercept $\beta_0$ is the logit accuracy of the reference, each configuration coefficient is the effect of changing the configuration on MNIST, each dataset coefficient is how the default configuration on another dataset differs from the reference, and each interaction is how a configuration effect changes on that dataset.

Appendix~\ref{sec:app:model_sel} compares this specification with alternatives that add a per-seed random intercept, treat dataset as a random effect, estimate one dispersion per dataset, or use a binomial likelihood. The uncertainty analyses of Experiment~3 are reported descriptively, as means with standard deviations or ranges over the five seeds, because they measure how well each score ranks errors or separates out-of-distribution images within a single configuration, \textit{RF}, rather than testing a difference between configurations, and because their outcomes, an AUROC or a coverage, are not counts of correctly classified test items to which the beta-binomial model applies.

\subsection{Experiment 1: Unsupervised model}
\label{sec:exp1}
The unsupervised model is the first network we investigate, in which the input layer projects
either through oriented RFs or through random connectivity of matched total input
drive. Holding the network size and simulation length fixed, we vary the mechanisms that
govern plasticity and weight distribution, which identifies the components the network depends
on and those that can be omitted from the supervised model.

\subsubsection{Protocol}
All conditions are defined relative to the default configuration, \textit{Default}: oriented RFs under trace-STDP, with recurrent excitation and fixed lateral inhibition, and every other condition makes a single change to it. Signed labels add ($+$) or remove ($-$) a component: \textit{$+$iSTDP} makes the inhibitory weights plastic under the inhibitory STDP (iSTDP) rule of \citet{vogels_inhibitory_2011}, \textit{$-$Recurrence} removes recurrent excitation, and \textit{$-$Inhibition} removes lateral inhibition. Unsigned labels replace a component: \textit{Triplet} replaces trace-STDP with the triplet rule \citep{pfister_triplets_2006}, \textit{Random} replaces the RFs with random connectivity of matched input drive, and \textit{Frozen} disables plasticity altogether.

In the beta-binomial GLM (Appendix~\ref{sec:app:glm_unsup}), the reference is \textit{Default} on MNIST, and each of the six other conditions receives one configuration coefficient and three interaction coefficients, which together with the three dataset coefficients gives $M = 27$ (Table~\ref{tab:glm_phase1}).

Accuracy is computed by an $L_1$-regularized multinomial logistic regression (the linear classifier) with standard regularization strength, fitted with the SAGA solver \citep{defazio_saga_2014} to the standardized excitatory firing rates evoked by $5{,}000$ training images with static weights after training, and evaluated on the rates evoked by the test set.

\subsubsection{Receptive fields under unsupervised learning}
\begin{figure}[ht]
    \centering
    \includegraphics{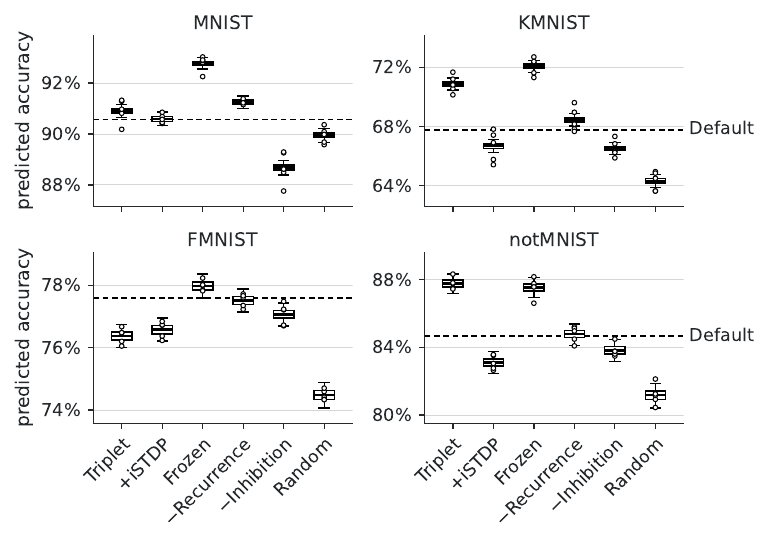}
    \caption{Predicted linear classifier accuracy of the unsupervised model on MNIST, KMNIST, FMNIST, and notMNIST for the six conditions that each change one component of \textit{Default} (dashed line). Boxes summarize the uncertainty of the mean accuracy predicted by the fitted beta-binomial model, whiskers give its $95\%$ interval, and circles the five individual observed seeds; \textit{Default} is the oriented receptive fields condition under trace-STDP with recurrent excitation and fixed lateral inhibition; each other condition adds ($+$), removes ($-$), or replaces (unsigned) one component (Section~\ref{sec:exp1}). Each panel has its own accuracy scale.}
    \label{fig:phase_1_predicted}
\end{figure}

RF connectivity outperforms random connectivity on every dataset, but none of the unsupervised plasticity rules (trace-STDP, triplet-STDP, and iSTDP) improves on the original RF weight structure: averaged over the four datasets, \textit{Frozen}, which retains the RF structure unchanged, reaches $82.6\%$ accuracy, against $80.1\%$ for \textit{Default} and $77.5\%$ for \textit{Random}. Figure~\ref{fig:phase_1_predicted} shows how each change from \textit{Default} varies across the datasets, and the GLM coefficients below quantify these effects (Appendix~\ref{sec:app:glm_unsup}).

Disabling plasticity has the largest effect of any single change on MNIST ($\hat{\beta}_3 = 0.290$, $p<.001$), and \textit{Frozen} stays ahead of \textit{Default} on KMNIST and notMNIST; only on FMNIST does a negative interaction ($\hat{\beta}_{12} = -0.267$, $p<.001$) cancel the advantage. Neither alternative learning rule differs from trace-STDP on MNIST (\textit{Triplet}: $\hat{\beta}_5 = 0.041$, $p = .067$; \textit{$+$iSTDP}: $\hat{\beta}_6 = 0.003$, $p = .907$). \textit{Triplet} gains on KMNIST and notMNIST through positive interactions ($\hat{\beta}_{20} = 0.105$ and $\hat{\beta}_{26} = 0.223$, $p < .001$) but loses on FMNIST, whereas \textit{$+$iSTDP} loses on all three datasets other than MNIST ($\hat{\beta}_{15} = -0.060$, $\hat{\beta}_{21} = -0.053$, and $\hat{\beta}_{27} = -0.116$, $p \leq .042$).

Removing lateral inhibition is the most harmful connectivity change, with the largest
penalty of any condition on MNIST ($\hat{\beta}_4 = -0.203$, $p<.001$), whereas removing
recurrent excitation slightly improves accuracy on MNIST ($\hat{\beta}_2 = 0.082$, $p <.001$), which indicates that recurrence contributes little to the representation.
Replacing the RFs with random connectivity bears a low cost on MNIST
($\hat{\beta}_1 = -0.072$, $p <.001$), but all of its interactions are negative, so the
penalty grows on the other datasets and \textit{Random} ends up the least accurate
configuration. The variation between runs beyond binomial sampling is small ($\hat{\phi} = 2.4\times10^{5}$), so the fit is practically binomial.

\subsection{Experiment 2: Supervised model}
The second experiment moves to the supervised model. Unsupervised STDP is replaced by the R-Hebb rule, the excitatory layer is partitioned into populations with winner-take-all inhibition, excitatory recurrence is
removed, and a rate-based readout trained with the softmax delta rule is added. Within this model we change a single component: the weight structure or hidden-layer plasticity, and hold everything else fixed. 

\subsubsection{Protocol}
\label{sec:exp:sup:prot}
\textit{GLM.} The default configuration of the supervised model, \textit{RF}, combines RF connectivity, the R-Hebb rule on the input weights of the excitatory layer, and the softmax delta rule in the readout, and each of the other two configurations changes a single component. In \textit{Random}, the RF
connectivity is replaced by random connectivity of matched input drive, isolating the effect of
weight structure. In \textit{Frozen}, the RF weights are held at their
initialization (no R-Hebb), while the readout still learns with the softmax delta rule,
isolating the contribution of hidden-layer learning. In Equation~\eqref{eq:glm_lin}, each of the two conditions other than \textit{RF} receives one configuration coefficient and three interaction coefficients, which together with the three dataset coefficients gives $M = 11$ (Table~\ref{tab:glm_phase2}).

\textit{Evaluation.} In place of the linear classifier, we evaluate accuracy with the \textit{learned readout} that the
supervised architecture provides. Every excitatory neuron projects to each of the ten readout neurons, one per class (Figure~\ref{fig:met:sup_arch}), and these units give the network's \emph{own} class predictions. Unlike the linear classifier, the readout weights are learned online during training (Equation~\eqref{eq:delta_softmax}), rather than fitted after training to fixed features. After training, plasticity is switched off, the network is returned to its resting state, and each held-out test image is presented once. The excitatory spike counts $\nu_i$ in response to the image are normalized to $r_i$ (Equation~\eqref{eq:r_softmax}), and the predicted class is the readout neuron receiving the largest total presynaptic activity scaled by its weights
\begin{equation}
    \hat{y}(t) = \operatorname*{arg\,max}_k \sum_i w_{ik}(T_{\text{train}})\, r_i(t),
\end{equation}
where $t > T_{\text{train}}$ is the end of the trial in which a test image is presented. 

\subsubsection{Receptive fields under reward-modulated plasticity}
\begin{figure}[ht]
    \centering
    \includegraphics{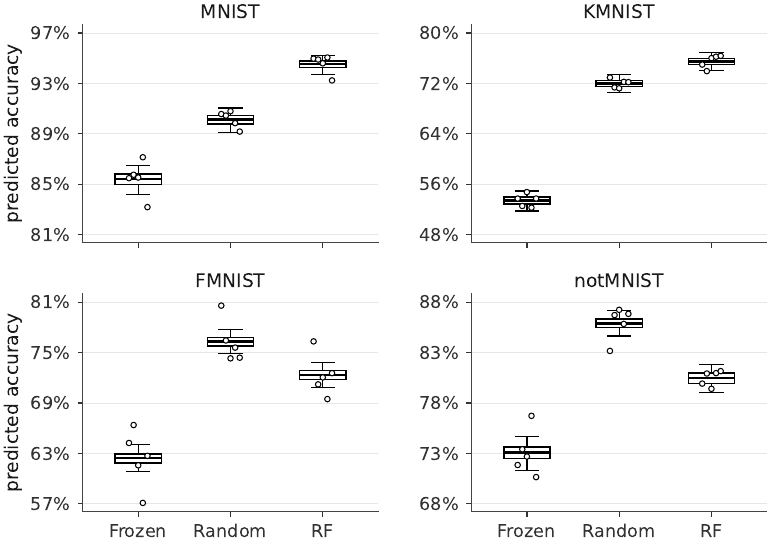}
    \caption{Predicted learned-readout test accuracy of the supervised model on MNIST, KMNIST, FMNIST, and notMNIST for \textit{RF} (receptive fields trained with R-Hebb), \textit{Random} (random connectivity trained with R-Hebb), and \textit{Frozen} (receptive fields held at their initialization). Boxes summarize the uncertainty of the mean accuracy predicted by the fitted beta-binomial model, whiskers give its $95\%$ interval, and circles the five individual observed seeds. The readout is trained in all three conditions. Each panel has its own accuracy scale.}
    \label{fig:phase2_glm}
\end{figure}

Under R-Hebb, plasticity improves on the frozen RFs on every dataset, whereas the
benefit of RFs over random connectivity depends on the dataset
(Figure~\ref{fig:phase2_glm}). The beta-binomial GLM (Table~\ref{tab:glm_phase2}) takes \textit{RF} on MNIST as its reference.

\begingroup
\setlength{\LTpost}{0pt}
\begin{longtable}{>{\raggedright\arraybackslash}p{4.3cm}>{\raggedleft\arraybackslash}p{1.2cm}>{\raggedleft\arraybackslash}p{1.2cm}>{\raggedleft\arraybackslash}p{1.2cm}>{\raggedright\arraybackslash}p{0.6cm}}
    \caption{Experiment 2 beta-binomial GLM of learned-readout accuracy: fixed-effect
    estimates on the logit scale. The reference is \textit{RF} (receptive
    fields trained with R-Hebb) on MNIST, so \textit{Random} and \textit{Frozen} are the effects on
    MNIST of replacing the receptive fields with random connectivity and of disabling
    R-Hebb, and each interaction row is how that effect changes on the named
    dataset.\label{tab:glm_phase2}}\\
    \toprule
    \textbf{Fixed effect} & Est. & \textit{z} & \textit{p} & \\
    \midrule
    \endfirsthead
    \toprule
    Fixed effect & Est. & \textit{z} & \textit{p} & \\
    \midrule
    \endhead
    $\hat{\beta}_0$ (intercept) & 2.850 & 38.90 & $<.001$ & ***\\
    \multicolumn{5}{l}{\textit{Configuration (vs.\ \textit{RF})}}\\
    $\hat{\beta}_{1}$ (Random) & $-$.638 & $-$6.92 & $<.001$ & ***\\
    $\hat{\beta}_{2}$ (Frozen) & $-$1.082 & $-$12.41 & $<.001$ & ***\\
    \multicolumn{5}{l}{\textit{Dataset (vs.\ MNIST)}}\\
    $\hat{\beta}_{3}$ (FMNIST) & $-$1.888 & $-$22.96 & $<.001$ & ***\\
    $\hat{\beta}_{4}$ (KMNIST) & $-$1.724 & $-$20.79 & $<.001$ & ***\\
    $\hat{\beta}_{5}$ (notMNIST) & $-$1.436 & $-$16.55 & $<.001$ & ***\\
    \multicolumn{5}{l}{\textit{Configuration $\times$ dataset}}\\
    $\hat{\beta}_{6}$ (Random$\times$FMNIST) & .846 & 7.91 & $<.001$ & ***\\
    $\hat{\beta}_{7}$ (Frozen$\times$FMNIST) & .628 & 6.22 & $<.001$ & ***\\
    $\hat{\beta}_{8}$ (Random$\times$KMNIST) & .455 & 4.27 & $<.001$ & ***\\
    $\hat{\beta}_{9}$ (Frozen$\times$KMNIST) & .093 & 0.92 & $.358$ & \\
    $\hat{\beta}_{10}$ (Random$\times$notMNIST) & 1.036 & 8.93 & $<.001$ & ***\\
    $\hat{\beta}_{11}$ (Frozen$\times$notMNIST) & .666 & 6.22 & $<.001$ & ***\\
\end{longtable}
\setlength{\LTpre}{0pt}\setlength{\LTpost}{\bigskipamount}
\begin{longtable}{>{\raggedright\arraybackslash}p{4.3cm}>{\raggedleft\arraybackslash}p{1.2cm}>{\raggedleft\arraybackslash}p{1.2cm}>{\raggedleft\arraybackslash}p{1.2cm}>{\raggedright\arraybackslash}p{0.6cm}}
    \midrule
    \textbf{Parameter} & Est. & & & \\
    \midrule
    \endfirsthead
    \toprule
    Parameter & Est. & & & \\
    \midrule
    \endhead
    \multicolumn{5}{l}{\textit{Dispersion}}\\
    Model & 768 & & &\\
    \bottomrule
    \addlinespace[8pt]
    \caption*{Wald $p$-values. Significance: * $p<.05$, ** $p<.01$, *** $p<.001$.}\\
\end{longtable}
\addtocounter{table}{-1}
\endgroup

Disabling R-Hebb has the larger effect of the two changes. On MNIST, \textit{Frozen} lowers
the learned readout's accuracy from $94.6\%$ to $85.4\%$ ($\hat{\beta}_2 = -1.082$,
$p<.001$), and although its interactions with the other datasets are positive, none outweighs
this main effect, so \textit{Frozen} is the least accurate configuration on every dataset.

Replacing the RFs with random connectivity also lowers accuracy on MNIST, to $90.2\%$ ($\hat{\beta}_1 = -0.638$, $p<.001$), but all three of its interactions are positive ($p<.001$). On KMNIST the interaction ($\hat{\beta}_8 = 0.455$) recovers only part of the main effect, so the RFs keep their lead, whereas on FMNIST and notMNIST it exceeds the main effect ($\hat{\beta}_6 = 0.846$ and $\hat{\beta}_{10} = 1.036$) and random connectivity becomes the more accurate of the two, reaching $86.0\%$ on notMNIST against $80.5\%$ for \textit{RF}. The dispersion ($\hat{\phi} = 768$) shows that runs vary more than binomial sampling alone predicts.

In the supervised model, hidden-layer plasticity therefore helps: R-Hebb improves on the frozen RFs on every dataset, whereas no unsupervised rule did in Experiment~1. The RFs themselves help on the two handwritten datasets, MNIST and KMNIST, and cost accuracy on FMNIST and notMNIST.

\subsection{Experiment 3: Uncertainty of the supervised model}
Experiment~2 establishes how accurately the supervised model classifies, but a practical classifier must also recognize when its predictions should not be trusted. We examine two forms of model uncertainty. Within the training distribution, we use the PE of the readout to abstain on the least confident inputs and measure the resulting trade-off between coverage and accuracy. To measure how well PE separates the network's errors from its correct predictions, independently of how many errors it makes, we complement selective accuracy with the area under the receiver operating characteristic curve (AUROC): the probability that a randomly chosen incorrect prediction has a higher PE than a randomly chosen correct one, where $0.5$ means PE ranks the errors no better than chance and $1$ that every error is less confident than every correct prediction. Outside the training distribution, a model trained exclusively on MNIST still assigns every input to one of its ten classes, so its predictions on unseen datasets are erroneous by construction. We therefore test whether scores computed from the trained model can reject such out-of-distribution (OOD) input from KMNIST, notMNIST, and FMNIST, comparing PE, population entropy, and the Mahalanobis distance of the excitatory spike counts against the pixel principal component analysis (PCA) residual, a detector that uses no network.

\subsubsection{Protocol}
\textit{Predictive entropy (PE).} We compute PE to capture the network's confidence in its
predictions. Using the probability scores $p_k(t)$ from Equation~\eqref{eq:pj_softmax},
PE is
\begin{equation}
    \text{PE}(t)=-\sum_{k=1}^{K}p_k(t)\ln p_k(t).
\end{equation}
A value close to $0$ indicates strong confidence with little competition between classes, while a value approaching the maximum $\ln 10 \approx 2.30$ indicates a diffuse, less confident output; exponentiating PE gives the perplexity, a value between $1$ and $K$ that counts the classes effectively in contention. Ranking the test items by PE, the model answers only the least uncertain fraction of them, the coverage, and abstains on the rest; selective accuracy is the accuracy on the answered items. We report selective accuracy at $90\%$ coverage, the largest coverage at which selective accuracy reaches $95\%$, $98\%$, or $99\%$, and the AUROC of PE (Table~\ref{tab:selective}).

\textit{Population entropy.} For each image we sum the spike counts within each population, $G_k(t) = \sum_{i \in k} \nu_i(t)$, normalize them to
$q_k(t) = G_k(t) / \sum_{k'} G_{k'}(t)$, and take the Shannon entropy $H_\text{pop}(t) = -\sum_{k} q_k(t) \ln q_k(t)$. Because each population is trained to respond to its own class, familiar input is expected to concentrate activity in one population and yield a low $H_\text{pop}(t)$, whereas input that belongs to no class should spread activity across populations.

\textit{Mahalanobis distance.} Let $\boldsymbol{\nu} \in \mathbb{R}^{N_{\text{exc}}}$ be the vector of excitatory spike counts evoked by an image. On held-out MNIST images we estimate one mean $\boldsymbol{\mu}_k$ per class and a single covariance $\hat{\Sigma}$ shared by all classes, computed from each image's deviation from its own class mean, and regularize it as $\hat{\Sigma} \leftarrow \hat{\Sigma} + \lambda \tfrac{\operatorname{tr}\hat{\Sigma}}{N_{\text{exc}}} \mathbb{I}$ with $\lambda = 0.01$ so that it can be inverted, close to the shrinkage that the Ledoit--Wolf estimator selects from the data for these networks ($\approx 0.014$ \citep{ledoit_well-conditioned_2004}). The score is the squared distance to the nearest class mean,
\begin{equation}
    D_M(\boldsymbol{\nu}) = \min_k \, (\boldsymbol{\nu} - \boldsymbol{\mu}_k)^\top \hat{\Sigma}^{-1} (\boldsymbol{\nu} - \boldsymbol{\mu}_k),
\end{equation}
measured in units of the spread of MNIST activity: deviations along directions in which the counts rarely vary count heavily, and deviations along directions in which they vary widely count little, so an image is flagged when its pattern of activity is unusual for every class, even if no single neuron is.

\textit{Pixel PCA residual.} As a detector that uses no network, we fit PCA to $20{,}000$ raw MNIST training images and keep the $L = 50$ first principal components, which together explain $82.5\%$ of the pixel variance, within the $70$--$90\%$ range conventionally used to choose the number of components \citep{jolliffe_principal_2002}. Each image $\mathbf{x}$ is centered on the MNIST mean $\bar{\mathbf{x}}$ and projected onto this subspace with the
$784 \times L$ component matrix $V$, and the score is the length of what the projection
leaves out,
\begin{equation}
    F(\mathbf{x}) = \left\lVert (\mathbf{x} - \bar{\mathbf{x}})
    - V V^\top (\mathbf{x} - \bar{\mathbf{x}}) \right\rVert_2 ,
\end{equation}
normalized by its average over the fitting images. A digit is reconstructed almost entirely
from its $L$ components, whereas a garment or a letter that fills the frame leaves a large
residual.

\textit{Thresholds and evaluation.} For OOD rejection, we apply AUROC to MNIST test images and OOD images instead of accuracy, so that it is the probability that an OOD image scores as more novel than an MNIST test image; like the AUROC of PE, it involves no threshold. To also report a concrete operating point, we threshold each OOD score at its $97.5$th percentile on held-out MNIST images not used for fitting, so that it rejects $2.5\%$ of valid input, and report the fraction of OOD input rejected at that threshold.

\subsubsection{Selective prediction}
\label{sec:sel_pred}
Withholding the least confident tenth of the test set raises the accuracy of the readout on all four datasets, from $94.6\%$ to $98.1\%$ on MNIST, from $80.5\%$ to $86.0\%$ on notMNIST, from $75.5\%$ to $80.4\%$ on KMNIST, and from $72.3\%$ to $76.2\%$ on FMNIST (Table~\ref{tab:selective}). How much this helps depends on how many of the withheld items are actual errors. On MNIST, the least confident tenth of the test set contains about two thirds of all misclassified items, so abstaining on it reduces the error rate on the answered items from $5.4\%$ to $1.9\%$. On FMNIST, the same tenth contains less than a quarter of the errors, and the error rate falls only from $27.7\%$ to $23.8\%$, while notMNIST and KMNIST lie in between, with about a third of their errors withheld. AUROC summarizes this ranking over all coverages rather than at a single one, and orders the datasets in the same way: PE ranks the errors best on MNIST ($0.933$), followed by notMNIST ($0.870$) and KMNIST ($0.843$), and worst on FMNIST ($0.757$).

\begin{figure}[ht]
\centering
\includegraphics{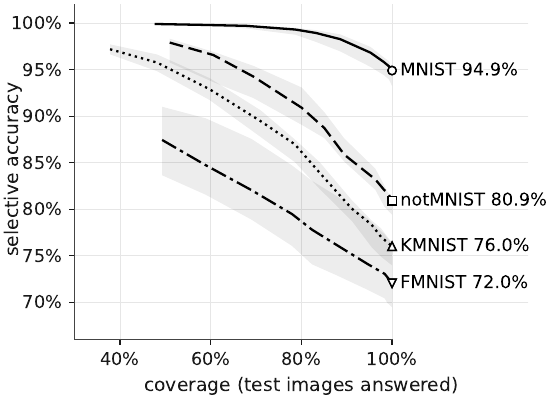}
\caption{Selective accuracy of the learned readout against coverage, withholding the test items with the highest predictive entropy. Lines give the median over five seeds, shaded bands the range across seeds, and markers at coverage $1.0$ the median full-test accuracy.}
\label{fig:res:risk_coverage}
\end{figure}

Fixing a target accuracy rather than a coverage separates the datasets sharply. Selective accuracy reaches $98\%$ at up to $90.6\%$ coverage on MNIST, $42.5\%$ on notMNIST, $28.5\%$ on KMNIST, and $2.2\%$ on FMNIST. FMNIST and KMNIST are nearly equally accurate at full coverage ($72.3\%$ against $75.5\%$), so both must reject a similar share of errors, yet to attain $98\%$ selective accuracy FMNIST keeps about a thirteenth of the coverage KMNIST keeps. The gap therefore comes from how well PE ranks the errors rather than how many there are: selective prediction helps most where PE separates errors from correct predictions (Figure~\ref{fig:res:risk_coverage}).

\begin{table}[ht]
\caption{Selective prediction with the learned readout of \textit{RF}, abstaining on high predictive entropy.}\label{tab:selective}
\footnotesize
\setlength{\tabcolsep}{4pt}
\begin{tabular}{@{}lrrrrrr@{}}
\toprule
& \multicolumn{2}{c}{Accuracy (\%)} & & \multicolumn{3}{c}{Coverage (\%) at target accuracy} \\
\cmidrule(lr){2-3}\cmidrule(lr){5-7}
Dataset & Full test set & At $90\%$ coverage & AUROC & $95\%$ & $98\%$ & $99\%$ \\
\midrule
MNIST & $94.6 \pm 0.8$ & $98.1 \pm 0.6$ & $.933 \pm .007$ & $99.1 \pm 1.6$ & $90.6 \pm 3.2$ & $83.6 \pm 3.9$ \\
notMNIST & $80.5 \pm 0.8$ & $86.0 \pm 0.6$ & $.870 \pm .016$ & $62.5 \pm 5.9$ & $42.5 \pm 7.7$ & $27.1 \pm 9.4$ \\
KMNIST & $75.5 \pm 1.0$ & $80.4 \pm 0.9$ & $.843 \pm .003$ & $49.2 \pm 2.9$ & $28.5 \pm 2.6$ & $16.1 \pm 2.5$ \\
FMNIST & $72.3 \pm 2.5$ & $76.2 \pm 2.8$ & $.757 \pm .021$ & $9.9 \pm 7.9$ & $2.2 \pm 2.5$ & $0.9 \pm 1.1$ \\
\botrule
\end{tabular}
\footnotetext{Values are means $\pm$ standard deviations over five seeds. Accuracy is on the full test set. AUROC is the probability that a randomly chosen incorrect prediction has higher predictive entropy than a randomly chosen correct one. Accuracy at $90\%$ coverage is the accuracy on the $90\%$ of test items with the lowest predictive entropy. Coverage at a target is the largest fraction of the test set that can be answered while the accuracy on the answered items stays at or above that target.}
\end{table}

\subsubsection{Rejecting out-of-distribution data}
\label{sec:res:ood}
We compare four scores, each computed independently for every image: the readout's PE, the entropy of the ten readout probabilities used for selective prediction above; population entropy, which is computed from the spike counts of each population; the Mahalanobis distance of the excitatory spike count vector to the nearest MNIST class mean; and the pixel PCA residual, which uses no network. PE, the readout's own confidence, separates MNIST from the out-of-distribution sets poorly, with AUROC between $0.753$ and $0.882$ across the three datasets. The two scores computed from the excitatory layer, the Mahalanobis distance and population entropy, perform better on notMNIST and FMNIST, though neither improves on PE for KMNIST. The Mahalanobis distance reaches $0.885$--$0.970$, and population entropy, which has no fitted parameters, reaches $0.765$--$0.907$.\footnote{The Mahalanobis score has fitted parameters, so its threshold is calibrated on a held-out half of the MNIST calibration split; fitting and calibrating it on the same data makes in-distribution scores optimistic and inflates the realized false-rejection rate from the nominal $2.5\%$ to $10.5\%$. On notMNIST, which has no official test split, every detector and every seed is scored on the same $10{,}000$ images, drawn once with a fixed seed from the $18{,}724$ pooled images.} Averaged over the datasets, moving from PE to the Mahalanobis distance raises AUROC from $0.809$ to $0.915$.

\begin{figure}[ht]
\centering
\includegraphics{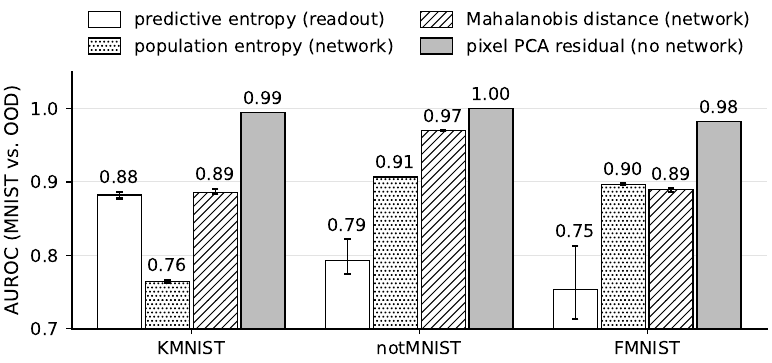}
\caption{Separability of MNIST test input from each out-of-distribution set, as $\mathrm{AUROC}$ of four detectors: the predictive entropy of the readout, population entropy across the ten populations, and the Mahalanobis distance in the excitatory spike count space, all computed from the network, against the residual outside MNIST's top-$50$ pixel principal subspace, which uses no network at all. Bars for the three network scores give the mean over five independently trained networks and whiskers the range between them; the pixel residual does not depend on the network.  The vertical axis starts at $0.7$.}
\label{fig:ood}
\end{figure}

The pixel PCA residual still outperforms all network scores, reaching $0.983$--$1.000$ (Figure~\ref{fig:ood}). This result is specific to the benchmark: these are centered $28 \times 28$ grayscale images on a uniform background, so MNIST occupies a low-dimensional region of pixel space that a linear subspace captures almost exactly. The network's contribution shows where low-level cues are weakest. KMNIST evokes nearly the same mean excitatory firing rate as MNIST ($2.13$ against $2.25$\,Hz), and on it a detector based on mean image intensity reaches an AUROC of only $0.745$, while the Mahalanobis distance reaches $0.885$. At a threshold refusing $2.5\%$ of valid MNIST, population entropy rejects $28$--$71\%$ of out-of-distribution input and the Mahalanobis distance $63$--$94\%$, against $90$--$100\%$ for the pixel residual. The network scores are means over five independently trained networks, between which population entropy and the Mahalanobis distance vary by less than $0.01$ in AUROC and PE by up to $0.10$; the pixel residual involves no training and is the same in every seed.

\section{Discussion}
\subsection{The benefits of spatial awareness}
\label{sec:dis:rf}
Overall, Experiments~1 and~2 show that RFs outperformed random connectivity on the thin strokes of MNIST and KMNIST in both models, but on the filled shapes of FMNIST and notMNIST only in the unsupervised model, and that plasticity improved on the frozen fields only in the supervised model, where a reward signal guides learning. In the unsupervised model, every plasticity rule we tested eroded the fields instead of refining them, so the frozen RFs remained the most accurate configuration. Because a comparison made in one network need not hold in another, we repeated it in the supervised model, which we developed on MNIST and then evaluated on the remaining datasets, and there R-Hebb improved on the frozen fields on every dataset; we compare the two models directly in Section~\ref{sec:dis:models}. In the supervised model, the advantage of RFs over random connectivity held on MNIST and KMNIST, and reversed on FMNIST and notMNIST.

We hypothesize that this discrepancy is due to the stroke width of the datasets and the weight field width. MNIST and KMNIST consist of thin strokes (Figure~\ref{fig:dataset_samples} in Appendix~\ref{sec:app:data}) comparable in width to an elongated field, so a field aligned with a stroke responds strongly and one orthogonal to it weakly, and each population inherits an orientation code that separates the classes. The glyphs of notMNIST and the garments of FMNIST instead fill much of the frame with thick strokes and uniform regions wider than any single field; such regions drive fields of every orientation at a location about equally, so orientation selectivity carries little information, whereas random connectivity samples pixels across the whole image and may retain more of the global shape.

The ablations of the unsupervised model shaped the subsequent supervised architecture. Removing lateral inhibition caused the largest loss of any single change, consistent with its role in forcing neurons to specialize on different inputs \citep{diehl_unsupervised_2015}, whereas removing recurrent excitation slightly improved accuracy on MNIST, and neither triplet-STDP nor iSTDP improved performance across datasets.

\subsection{Supervised versus unsupervised model}
\label{sec:dis:models}
Each model is evaluated with its own decoder: the supervised model with the readout it learns during training, and the unsupervised model, which has no readout of its own, with a linear classifier fitted after training. To compare the two models in matched configurations, Table~\ref{tab:model_comparison} pairs the two plastic configurations they share, RFs and random connectivity, each trained with the learning rule of its model, using the accuracies predicted by the GLM of each experiment.

\begin{table}[ht]
\caption{Predicted test accuracy (\%) of the unsupervised and supervised models in the two plastic configurations they share, from the beta-binomial GLM of each experiment. The unsupervised model is evaluated with the linear classifier and the supervised model with its learned readout. Frozen weights are omitted, since they serve as a control within each experiment.}\label{tab:model_comparison}
\footnotesize
\setlength{\tabcolsep}{4pt}
\begin{tabular}{@{}lrrrrr@{}}
\toprule
Model & MNIST & KMNIST & FMNIST & notMNIST & Mean \\
\midrule
\multicolumn{6}{@{}l}{\textit{Receptive fields (\textit{Default} and \textit{RF})}}\\
Unsupervised & $90.6 \pm 0.1$ & $67.8 \pm 0.2$ & $77.6 \pm 0.2$ & $84.6 \pm 0.3$ & $80.1$ \\
Supervised & $94.5 \pm 0.4$ & $75.5 \pm 0.7$ & $72.3 \pm 0.8$ & $80.4 \pm 0.7$ & $80.7$ \\
\addlinespace
\multicolumn{6}{@{}l}{\textit{Random connectivity (\textit{Random})}}\\
Unsupervised & $89.9 \pm 0.1$ & $64.3 \pm 0.2$ & $74.5 \pm 0.2$ & $81.2 \pm 0.4$ & $77.5$ \\
Supervised & $90.1 \pm 0.5$ & $72.0 \pm 0.8$ & $76.3 \pm 0.7$ & $85.9 \pm 0.6$ & $81.1$ \\
\botrule
\end{tabular}
\footnotetext{Values are predicted accuracies $\pm$ their standard errors. The mean is the unweighted average of the four predicted accuracies. The two GLMs are fitted separately, so the standard errors describe each model on its own and do not test the difference between them.}
\end{table}

With random connectivity, the supervised model is more accurate than the unsupervised model on every dataset except MNIST, where the two are level, and gains most on KMNIST and notMNIST (Table~\ref{tab:model_comparison}). With RFs, its advantage is confined to the two handwritten datasets, MNIST and KMNIST, whereas it is less accurate on FMNIST and notMNIST, so that averaged over the four datasets the supervised model reaches $81.1\%$ against $77.5\%$ with random connectivity but only $80.7\%$ against $80.1\%$ with RFs (Table~\ref{tab:model_comparison}).

The supervised RFs therefore keep their advantage on MNIST, on which we developed the supervised model, and on KMNIST, whose thin strokes resemble MNIST digits, whereas on FMNIST and notMNIST, whose filled shapes drive fields of every orientation about equally (Section~\ref{sec:dis:rf}), they fall behind both random connectivity and the unsupervised model.

Because the two models also differ in architecture, hyperparameters (Table~\ref{tab:hparams}), and decoder, and their GLMs are fitted separately, we treat them as two case studies of the same question. The supervised model is of interest not only for its accuracy but also for the signals it provides: its learned readout and class-assigned populations supply the confidence and population activity on which the uncertainty analyses of Experiment~3 rest.

\subsection{Abstention depends on error ranking}
Abstaining on the least confident inputs raised the accuracy of the readout on every dataset at the cost of answering fewer of them, but how much it helped depended on how well PE ranked the errors. On MNIST, the least confident tenth of the test set contained about two thirds of all misclassified items, so abstaining on it removed most of the errors while leaving nearly all correct predictions answered. On the other datasets, however, the least confident tenth of the test set contained a smaller share of the errors, and thus, abstaining on those samples did not confer the same relative improvement in accuracy (see Figure~\ref{fig:res:risk_coverage}).

How much abstention helps depends on two things, how many errors there are to remove and whether the network is uncertain about them. MNIST satisfies both, since the readout makes few errors and assigns most of them a high PE, so withholding a small share of the test set brings the remaining accuracy close to perfect. FMNIST and KMNIST show that accuracy on the full dataset alone does not predict this benefit by itself. The readout is about as accurate on the two datasets, yet to reach the same target accuracy as MNIST, the model can still answer a quarter of its dataset items on KMNIST, whereas it must abstain on nearly all of them on FMNIST. On this dataset the network is more often confidently wrong, so abstaining on predictions with high PE discards correct and incorrect predictions in similar proportions and improves the remaining accuracy only slightly. We suspect that many of these errors are confusions between visually similar garments, such as shirts, pullovers, and coats, which the readout assigns to the wrong class with high confidence and which a PE threshold therefore cannot catch.

Selective prediction is consequently most effective where the readout already discriminates well and least effective where confident errors are most frequent, which is where abstention would be most valuable. A low coverage at a target accuracy does not by itself reveal which factor is responsible, but the AUROC of PE separates the two: a high AUROC points to the dataset error rate, and a low AUROC to the model confidence. 

\subsection{Novelty detection in excitatory layer activity}
PE, which served well for abstaining on familiar input, separated MNIST from the out-of-distribution datasets poorly. The two scores computed from the excitatory layer, the Mahalanobis distance and population entropy, separated notMNIST and FMNIST considerably better, although neither improved on PE for KMNIST. They were also more consistent across seeds, so the excitatory layer offers a more reliable novelty signal as well as a stronger one.

We attribute the weakness of PE to what the readout is trained to do. The softmax delta rule trains the readout to assign each training image confidently to one of ten classes, and the readout reduces the activity of the whole excitatory layer to ten weighted sums, one per class. Novel input can therefore evoke an unusual pattern of activity and still produce a confident output \citep{ellingsen_outlier_2024}, as long as its ten sums resemble those of a familiar digit. Each readout neuron also receives input from the populations of competing classes, through weights that can become negative, so activity spread across several populations can still produce a confident output, which is exactly the pattern population entropy flags as novel. The Mahalanobis distance instead models the full distribution of MNIST activity, including directions that are irrelevant for classification but in which OOD input deviates, which may explain why it was the strongest network score on average \citep{lee_simple_2018}.

The two scores computed from the excitatory layer trade separation against simplicity. The Mahalanobis distance requires class means and a covariance fitted on held-out data, and a matrix inversion over the full excitatory layer, whereas population entropy needs only the spike counts of each population, which the network already computes, and has no fitted parameters. Population entropy is therefore the more natural candidate for an online novelty signal, at the cost of weaker separation.

None of the network scores matched the pixel PCA residual, which uses no network at all. This result reflects the pixel PCA method more than the network and the alternative metrics: MNIST digits are centered strokes on a uniform background that occupy a low-dimensional subspace of pixel space, and the out-of-distribution datasets differ from them in low-level properties, such as stroke width and the area of the frame they fill, which a linear subspace captures almost exactly. Pixel-space detectors are unlikely to transfer to natural images, where pixel statistics are dominated by background and texture \citep{ren_likelihood_2019}, but on MNIST-like benchmarks they should be reported as a baseline, since without one the novelty detection of a network cannot be distinguished from novelty that is already visible in the pixels.   

\subsection{Limitations}
\label{sec:dis:lim}
The first of four limitations concerns the comparison between our two models. The supervised model differs from the unsupervised one in its learning rule, but it also removes excitatory recurrence, confines inhibition to each population, and is evaluated with a learned readout instead of a linear classifier fitted after training. Differences between the two models may therefore reflect the decoder and the architecture as much as the learning rule, and with RFs the supervised model, which we developed on MNIST, was more accurate than the unsupervised model only on the two handwritten datasets (Table~\ref{tab:model_comparison}).

Second, we tested a single RF configuration, elongated, oriented, and excitatory only. We therefore cannot separate the contribution of locality from that of orientation and shape. In exploratory runs, isotropic Gaussian fields were less accurate than oriented ones, but we did not evaluate this formally. We also tuned the length and width of the fields on MNIST, on which we developed the supervised model, and kept them fixed for the other datasets, so the fields may be better matched to the thin strokes of MNIST and KMNIST than to the filled shapes of FMNIST and notMNIST, and tuning them for each dataset could narrow the gap we observed there. Fields with separate ON and OFF subregions, as in V1 simple cells \citep{hubel_receptive_1962}, would bring the model closer to biology and may suit datasets with thick strokes and filled shapes.

Third, the benchmarks consist of small grayscale images that conventional networks classify almost perfectly, and we include no conventional baseline such as a backpropagation-trained artificial, convolutional, or spiking network. Our question is relative, i.e., whether RFs help on natural images, the input that V1 simple cells are adapted to, and the gap between local rules and backpropagation on these datasets is documented elsewhere \citep{illing_biologically_2019}, but the absolute performance of our network remains without a reference point. Preliminary tests on the Street View House Numbers dataset \citep{netzer_reading_2011} showed that the network at its current size could not classify natural images reliably, so it remains open whether RFs help in the regime that motivates them, and whether pixel-space detectors would still outperform the network there.

Finally, the readout is the least biologically plausible part of the supervised model. It is trained with a softmax delta rule, in which each readout neuron's update depends on the activity of all other readout neurons. Its input is also normalized by the maximum spike count across the excitatory layer, a global operation that no single neuron could compute locally. In exploratory runs, training the readout with R-Hebb instead reduced accuracy, so we retained the delta rule and accepted this reduction in biological realism.

\subsection{Conclusion}
We compared oriented RFs with random connectivity of matched input drive in an unsupervised and a supervised SNN on MNIST, KMNIST, FMNIST, and notMNIST. In the unsupervised model, RFs outperformed random connectivity on every dataset, but no plasticity rule improved on the frozen RFs, and removing lateral inhibition in conjunction with plastic RF weights caused the largest loss of any single change. In the supervised model, R-Hebb improved on the frozen RFs on every dataset, whereas the advantage of RFs over random connectivity held on the two handwritten datasets, MNIST and KMNIST. Compared in matched configurations, the two models reached similar average accuracy with RFs, the supervised model leading on the handwritten datasets and the unsupervised model on FMNIST and notMNIST, whereas with random connectivity the supervised model was at least as accurate on every dataset. PE allowed the readout to raise its accuracy by abstaining on its least confident inputs, which was most effective where its errors were few and clearly separated from its correct predictions. On datasets the network never saw, the Mahalanobis distance and population entropy, both computed from the excitatory layer, detected OOD data better than PE on two of the three datasets, although a pixel-space detector that uses no network outperformed them all.

These results suggest that RFs, as one instance of biological realism, help most when the structure they impose matches the input, but do not confer an advantage across the board. The value of the fields also changed with the system around them: they outperformed random connectivity on every dataset in the unsupervised model, but only on the handwritten datasets in the supervised model, so a biologically motivated feature should be evaluated together with the network it is embedded in rather than in isolation. The frozen control was equally important, because without it the advantage that the initial weight structure provided would have been credited to plasticity, and it showed that plasticity improved on the frozen fields only in the supervised model. Because we tuned the length and width of the fields on MNIST and kept them fixed, the datasets on which they helped in the supervised model are those whose thin strokes resemble MNIST digits, and fitting the fields to each dataset, or letting their size and shape adapt during training, is a natural next step.

For uncertainty, the two questions we asked drew on different parts of the network: the confidence of the readout identified its likely errors on familiar input, whereas the activity of the excitatory layer was the better guide to unfamiliar input. Population entropy in particular requires only the spike counts of each population and no fitted parameters, which makes it a novelty signal that a network trained with local plasticity could compute online. On simple benchmarks like MNIST, however, a pixel-space detector should accompany any network-based novelty score as a baseline.

\newpage
\backmatter

\section*{Statements and Declarations}
\begin{itemize}
\item Funding: This work was funded by internal funds from the Norwegian University of Life Sciences.
\item Competing interests: The authors declare no competing interests.
\item Ethics approval and consent to participate: Not applicable.
\item Consent for publication: Not applicable.
\item Data availability: All datasets are publicly available (MNIST \citep{lecun_mnist_2010}, FMNIST \citep{xiao_fashion-mnist_2017}, KMNIST \citep{clanuwat_deep_2018}, notMNIST \citep{bulatov_notmnist_2011}).
\item Code availability: \url{https://github.com/AndrlmMass/snn-receptive-fields}.
\item Author contribution: Andreas Massey developed the research idea, wrote the code, analyzed the results, and wrote the manuscript. Domantas Sakalys contributed to the research idea and the code, and reviewed the manuscript. Torbj{\o}rn Vefferstad Ness and Aliaksandr Hubin contributed to the research idea and reviewed the manuscript. Gaute Einevoll reviewed the manuscript.
\item Use of AI tools: A large language model assistant was used for coding and editing text; its use is described in the Methods (Section~\ref{sec:met:ai}), and the authors take full responsibility for the content.
\end{itemize}

\bibliography{references}

\newcounter{mainfigures}\setcounter{mainfigures}{\value{figure}}
\newcounter{maintables}\setcounter{maintables}{\value{table}}
\begin{appendices}
\setcounter{figure}{\value{mainfigures}}
\setcounter{table}{\value{maintables}}
\counterwithout{figure}{section}
\counterwithout{table}{section}
\renewcommand{\thefigure}{\arabic{figure}}
\renewcommand{\thetable}{\arabic{table}}

\section{Hyperparameters}
\label{sec:app:hyperparameters}

\begin{longtable}{m{1.8cm}m{4.6cm}m{2.3cm}m{2.3cm}}
\caption{Configuration of the two main runs. The unsupervised column is the recurrent network without populations trained with trace-STDP; the supervised
column is the network with populations trained with R-Hebb and the learned readout. A dash marks a parameter that does not apply to that model.
Both models were run for five seeds and three epochs on identical data splits.}
\label{tab:hparams}\\
\toprule
Parameter & Descriptor & Unsupervised & Supervised \\
\midrule
\endfirsthead

\toprule
Parameter & Descriptor & Unsupervised & Supervised \\
\midrule
\endhead

\multicolumn{4}{@{}l}{\textit{Network}}\\
$N_{\text{in}}$  & Input neurons        & 784 & 784 \\
$N_{\text{exc}}$ & Excitatory neurons   & 1024 & 1000 \\
$N_{\text{inh}}$ & Inhibitory neurons   & 1024 & 1000 \\
$N_{\text{exc}}^{k}$ & Neurons per population & --- & 100 \\
$K$ & Dataset classes & 10 & 10\\
$N_{\text{out}}$ & Readout neurons & --- & 10 \\
$\rho_{\text{in}\to\text{exc}}$  & Conn. density (random)\textsuperscript{a} & 1\% & 1\% \\
$\mathcal{W}_{\text{in}\to\text{exc}}$ & Synaptic weight (random)\textsuperscript{a} & $4.0$ & $4.0$ \\
$\rho_{\text{exc}\to\text{exc}}$ & Conn. density (random)\textsuperscript{a} & 1\% & --- \\
$\mathcal{W}_{\text{exc}\to\text{exc}}$ & Synaptic weight (random)\textsuperscript{a} & $1.0$ & --- \\
$\rho_{\text{exc}\to\text{inh}}$ & Conn. density & 0.1\% & 0.1\% \\
$\mathcal{W}_{\text{exc}\to\text{inh}}$ & Synaptic weight & $20$ & $50$ \\
$\rho_{\text{inh}\to\text{exc}}$ & Conn. density & 99.9\% & 99\%\textsuperscript{b} \\
$\mathcal{W}_{\text{inh}\to\text{exc}}$ & Synaptic weight & $-0.1$ & $-2.0$ \\
\addlinespace
\multicolumn{4}{@{}l}{\textit{Receptive fields}}\\
$n_{\theta}$      & Preferred orientations & 4 & 4 \\
$\sigma_{x}$      & RF elongation length & 3.0 px & 3.0 px \\
$\gamma$          & Width-to-length ratio & 0.4 & 0.4 \\
$\xi$             & Tiling center margin & 0 px & 4 px \\
\addlinespace
\multicolumn{4}{@{}l}{\textit{Plasticity}}\\
rule                & Learning rule & trace-STDP & R-Hebb \\
$\eta_{\text{hid}}$ & Excit. layer learning rate & $4\times10^{-4}$ & $5\times10^{-6}$ \\
$\eta_{\text{out}}$ & Readout learning rate & --- & $0.1$ \\
$\kappa$            & Soft-bound exponent & $0.5$ & $0.6$ \\
$w_{\min}^{\text{exc}}$ & Min. excitatory weight & $0.01$ & $0.01$ \\
$w_{\max}^{\text{exc}}$ & Max. excitatory weight & $10$   & $25$ \\
$\tau_{\text{trace}}$ & Trace time constant & 20 ms & --- \\
$T_{\text{weight}}$ & Weight update interval & 100 ms & $T_{\text{image}}$ \\
$\zeta$             & Target fraction & --- & $0.1$ \\
$\bar{R}$           & Reward baseline & --- & $-0.8$ \\
$x_{\text{tar}}^{l}$  & Potentiation threshold & mean trace\textsuperscript{c} & --- \\
\addlinespace
\multicolumn{4}{@{}l}{\textit{iSTDP}}\\
$\eta_{\text{inh}}$ & iSTDP learning rate & $0.01$ & --- \\
$f_0$               & iSTDP target rate & 5 Hz & --- \\
$w_{\min}^{\text{inh}}$ & Min. inhibitory weight & $-25$ & --- \\
$w_{\max}^{\text{inh}}$ & Max. inhibitory weight & $-0.01$ & --- \\
\addlinespace
\multicolumn{4}{@{}l}{\textit{Triplet rule}\textsuperscript{d}}\\
$\tau_x$            & Slow presyn. time const. & 101 ms & --- \\
$\tau_y$            & Slow postsyn. time const. & 125 ms & --- \\
$A_2^{+}$           & Pair LTP amplitude & $5\times10^{-10}$ & --- \\
$A_3^{+}$           & Triplet LTP amplitude & $6.2\times10^{-3}$ & --- \\
$A_2^{-}$           & Pair LTD amplitude & $7\times10^{-3}$ & --- \\
$A_3^{-}$           & Triplet LTD amplitude & $2.3\times10^{-4}$ & --- \\
\addlinespace
\multicolumn{4}{@{}l}{\textit{Regularization}}\\
$T_{\text{reg}}$  & Normalization interval & 1050 ms & 350 ms \\
\addlinespace
\multicolumn{4}{@{}l}{\textit{Neurodynamics}}\\
$\Delta t$        & Simulation time step & \multicolumn{2}{c}{1 ms} \\
$\tau_m^{\text{exc}}$    & Membrane time constant & \multicolumn{2}{c}{20 ms} \\
$\tau_m^{\text{inh}}$    & Membrane time constant & \multicolumn{2}{c}{15 ms} \\
$\tau_{\text{syn}}^{\text{exc}}$ & Synaptic current constant & \multicolumn{2}{c}{10 ms} \\
$\tau_{\text{syn}}^{\text{inh}}$ & Synaptic current constant & \multicolumn{2}{c}{9 ms} \\
$U_{\text{rest}}$ & Resting potential & \multicolumn{2}{c}{$-70$ mV} \\
$U_{\text{reset}}$& Reset potential & \multicolumn{2}{c}{$-80$ mV} \\
$U_{\max}$        & Max potential & \multicolumn{2}{c}{$40$ mV} \\
$U_{\min}$        & Min potential & \multicolumn{2}{c}{$-100$ mV} \\
$U_{\text{th}}^0$ & Baseline threshold & \multicolumn{2}{c}{$-55$ mV} \\
$R_m$             & Membrane resistance & \multicolumn{2}{c}{$15$ M$\Omega$} \\
$\tau_{\text{th}}$ & Adaptation time constant & \multicolumn{2}{c}{200 ms} \\
$\vartheta$       & Threshold jump & \multicolumn{2}{c}{0.5 mV} \\
\addlinespace
\multicolumn{4}{@{}l}{\textit{Data} (notMNIST: $15{,}000$ training and $2{,}500$ test images)}\\
$f_{\max}$        & Max spiking rate & \multicolumn{2}{c}{90 Hz} \\
$T_{\text{image}}$ & Trial duration & \multicolumn{2}{c}{350 ms} \\
$N_{\text{train}}$ & Training samples & \multicolumn{2}{c}{$59{,}000$} \\
$N_{\text{val}}$  & Validation samples & \multicolumn{2}{c}{$1{,}000$} \\
$N_{\text{test}}$ & Test samples & \multicolumn{2}{c}{$10{,}000$} \\
$N_{\text{batch}}$ & Batch size & \multicolumn{2}{c}{$1{,}000$} \\
$E$               & Epochs & \multicolumn{2}{c}{3} \\
---               & Seeds & \multicolumn{2}{c}{5} \\
\addlinespace
\multicolumn{4}{@{}l}{\textit{Evaluation}}\\
$N_{\text{classifier}}$ & Classifier fitting samples & $5{,}000$ & --- \\
\addlinespace
\multicolumn{4}{@{}l}{\textit{Uncertainty}\textsuperscript{e}}\\
$L$               & PCA components & --- & 50 \\
$N_{\text{PCA}}$  & PCA fitting images & --- & $20{,}000$ \\
$\lambda$         & Covariance shrinkage & --- & $0.01$ \\
$N_{\text{fit}}$  & Mahalanobis fit images & --- & $2{,}500$ \\
$N_{\text{cal}}$  & Threshold calib. images & --- & $2{,}500$ \\
---               & False-rejection rate & --- & 2.5\% \\
$N_{\text{OOD}}$  & Images per OOD dataset & --- & $10{,}000$ \\
\bottomrule
\multicolumn{4}{p{12.2cm}}{\footnotesize \textsuperscript{a}Receptive field weights are rescaled so each neuron's total input weight equals $\rho N\mathcal{W}$, the random arm's expected total.} \\
\multicolumn{4}{p{12.2cm}}{\footnotesize \textsuperscript{b}Within each population.} \\
\multicolumn{4}{p{12.2cm}}{\footnotesize \textsuperscript{c}Mean presynaptic trace of layer $l$, recomputed at every weight update.} \\
\multicolumn{4}{p{12.2cm}}{\footnotesize \textsuperscript{d}\textit{Triplet} condition only, in the notation of \citet{pfister_triplets_2006}; it uses $\kappa = 0.6$ and otherwise the trace-STDP settings above.} \\
\multicolumn{4}{p{12.2cm}}{\footnotesize \textsuperscript{e}Experiment~3. For out-of-distribution rejection, we train five further MNIST networks with the same configuration as \textit{RF}, holding out $5{,}000$ of the training images instead of $1{,}000$: the first half fits the Mahalanobis score and the second half calibrates its rejection threshold, whereas the thresholds of the scores without fitted parameters are calibrated on all $5{,}000$, and every detector is evaluated on the official MNIST test split. Training on $55{,}000$ rather than $59{,}000$ images did not lower accuracy, as these networks reach $94.7\%$ on the MNIST test set, against $94.6\%$ in Experiment~2.}\\
\end{longtable}

\section{Learning}
\subsection{Normalization}
\label{sec:app:norm}
To prevent the runaway growth of Hebbian learning and to keep the input drive of RFs and random connectivity matched, we periodically rescale the weights onto the excitatory layer: the input-to-excitatory weights in both models and, in the unsupervised model, the recurrent excitatory weights. The rescaling is applied at update times $t_n$: after every trial in the supervised model ($T_{\text{reg}} = T_{\text{image}}$), and in the unsupervised model at the first update at or after every third trial ($T_{\text{reg}} = 3\,T_{\text{image}}$). At such an update time, after the learning update of Equation~\eqref{eq:weight_update}, the incoming weights of every postsynaptic neuron $j$ are multiplied by a common factor,
\begin{equation}
    w_{ij}(t_n) \leftarrow \Omega_j(t_n)\, w_{ij}(t_n),
    \qquad
    \Omega_j(t_n) = \frac{\sum_{i} w_{ij}(0)}{\sum_{i} w_{ij}(t_n)},
\end{equation}
so that the total input weight of each neuron returns to its initial value while the relative structure of its weights is preserved, and the next learning update starts from the rescaled weights.

\subsection{Vogels' iSTDP}
\label{sec:app:Vogels}
In the \textit{$+$iSTDP} condition, the weights from the inhibitory to the excitatory layer are plastic under the rule of \citet{vogels_inhibitory_2011}. These weights are negative, so the rule strengthens inhibition by making $w_{ij}$ more negative, and at every update time $t_n$ changes the weight of the synapse from inhibitory neuron $i$ to excitatory neuron $j$ by
\begin{equation}
    \Delta w_{ij}(t_n) \;=\; -\eta_{\text{inh}} \times
    \begin{cases}
        x^i_{\text{pre}}(t_n) & \text{when neuron } j \text{ spikes at } t_n, \\
        x^j_{\text{post}}(t_n) - 2 f_0 \tau_{\text{trace}} & \text{when neuron } i \text{ spikes at } t_n,
    \end{cases}
\end{equation}
where $x^i_{\text{pre}}$ and $x^j_{\text{post}}$ are spike traces as in trace-STDP, with time constant $\tau_{\text{trace}}$, and $f_0$ is the target firing rate toward which the rule drives each excitatory neuron. Updates are soft-bounded as in R-Hebb, with $w_{ij}(t_{n-1})$ in the bound, the trace-STDP exponent $\kappa$, and the inhibitory weight limits $w_{\min}^{\text{inh}}$ and $w_{\max}^{\text{inh}}$, and are applied at the same update times $t_n$ as trace-STDP.

\section{Data}
\label{sec:app:data}
\begin{figure}[ht]
\centering
\includegraphics{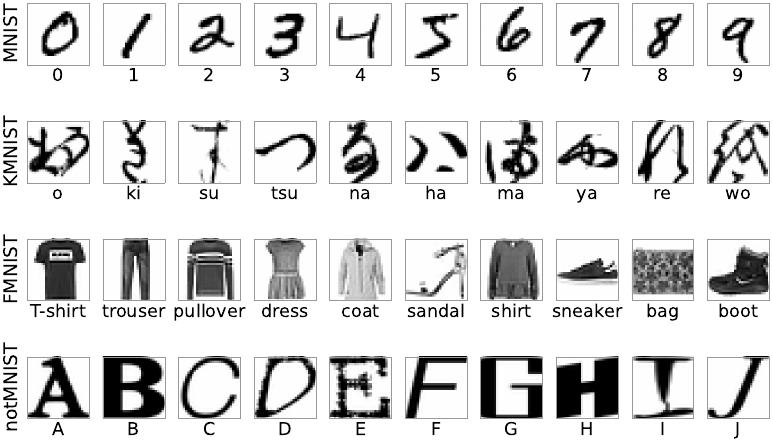}
\caption{One training image per class for each dataset, after the grayscale and
$28 \times 28$ resizing the model applies. Class indices $0$--$9$ are shared across
datasets but denote digits, hiragana characters, garments, and the letters A--J
respectively. notMNIST glyphs fill the frame, whereas MNIST and KMNIST strokes are thin
and centered.}
\label{fig:dataset_samples}
\end{figure}

\section{Model selection}
\label{sec:app:model_sel}
\begin{table}[ht]
\caption{BIC of alternative models relative to the model used in the main text (beta-binomial, dataset as a fixed effect, one dispersion shared across datasets, no random effects), in both experiments. Each row changes one component; positive values favor the model used.}\label{tab:model_selection}
\small
\begin{tabular}{@{}llrr@{}}
\toprule
Component & Alternative & Experiment~1 & Experiment~2 \\
\midrule
--- & Model used (BIC) & $1495.7$ & $782.6$ \\
\midrule
Seed term & Random intercept, $(1 \mid \text{seed})$ & n.e. & $+4.1$ \\
\midrule
Dataset term & Random intercept, $(1 \mid \text{dataset})$ & $+170.0$ & $+65.2$ \\
 & $+\,(1 \mid \text{configuration}{:}\text{dataset})$ & $+46.6$ & $+32.6$ \\
\midrule
Response distribution & Beta-binomial, $\phi$ per dataset & n.e. & $-7.5$ \\
 & Binomial & $-4.8$ & $+507.5$ \\
\botrule
\end{tabular}
\footnotetext{n.e.: not estimable. With a seed intercept in Experiment~1, the dispersion diverges ($\hat{\phi} \to \infty$) and the model reduces to a binomial with a seed intercept; with one dispersion per dataset, the dispersion of FMNIST and notMNIST diverges. BIC is comparable only within an experiment.}
\end{table}

Table~\ref{tab:model_selection} compares the GLM of Equations~\eqref{eq:glm_lik} and~\eqref{eq:glm_lin} with alternatives that change one component at a time. A per-seed random intercept does not improve the fit: in Experiment~2 its variance is estimated at zero and it raises BIC by $4.1$ points, and in Experiment~1 it cannot be estimated together with the dispersion. Treating dataset as a random effect raises BIC in both experiments by at least $32$ points, well beyond the difference of $10$ conventionally taken as very strong evidence \citep{kass_bayes_1995}, and a variance estimated from four datasets is poorly determined, so we treat the datasets as the conditions of interest. The choice of response distribution depends on how much accuracy varies between seeds beyond the spread that the test-set size alone implies. In Experiment~2, this extra spread is substantial, and the binomial, which cannot represent it, raises BIC by $508$ points. In Experiment~1, there is almost none, so the dispersion grows very large ($\hat{\phi} = 2.4\times10^{5}$) and the beta-binomial becomes practically identical to the binomial, with the same coefficients and likelihood; its BIC is higher by $4.8$ points only because it estimates one more parameter. A separate dispersion per dataset lowers BIC by $7.5$ points in Experiment~2, but cannot be estimated in Experiment~1, where FMNIST and notMNIST show no extra spread at all and their dispersions grow without bound. A single shared dispersion is therefore the only beta-binomial specification that can be fitted in both experiments.

\section{GLM unsupervised model table}
\label{sec:app:glm_unsup}
\footnotesize{
\begin{longtable}{lrrrl}
    \caption{Experiment 1 beta-binomial GLM of linear classifier accuracy: fixed-effect estimates
    on the logit scale. The reference is \textit{Default} (oriented receptive fields
    under trace-STDP, with recurrent excitation and fixed lateral inhibition) on MNIST,
    so each \textit{configuration} row is the effect on MNIST of changing that one
    component and each interaction row is how that effect changes on the named
    dataset.\label{tab:glm_phase1}}\\
    \toprule
    \textbf{Fixed effect} & Est. & \textit{z} & \textit{p} & \\
    \midrule
    \endfirsthead
    \toprule
    Fixed effect & Est. & \textit{z} & \textit{p} & \\
    \midrule
    \endhead
    $\hat{\beta}_0$ (intercept) & 2.262 & 144.83 & $<.001$ & ***\\
    \multicolumn{5}{l}{\textit{Configuration (vs.\ \textit{Default})}}\\
    $\hat{\beta}_{1}$ (Random) & $-$.072 & $-$3.30 & $<.001$ & ***\\
    $\hat{\beta}_{2}$ ($-$Recurrence) & .082 & 3.63 & $<.001$ & ***\\
    $\hat{\beta}_{3}$ (Frozen) & .290 & 12.30 & $<.001$ & ***\\
    $\hat{\beta}_{4}$ ($-$Inhibition) & $-$.203 & $-$9.57 & $<.001$ & ***\\
    $\hat{\beta}_{5}$ (Triplet) & .041 & 1.83 & $.067$ & \\
    $\hat{\beta}_{6}$ ($+$iSTDP) & .003 & 0.12 & $.907$ & \\
    \multicolumn{5}{l}{\textit{Dataset (vs.\ MNIST)}}\\
    $\hat{\beta}_{7}$ (FMNIST) & $-$1.020 & $-$53.50 & $<.001$ & ***\\
    $\hat{\beta}_{8}$ (KMNIST) & $-$1.519 & $-$82.45 & $<.001$ & ***\\
    $\hat{\beta}_{9}$ (notMNIST) & $-$.556 & $-$18.91 & $<.001$ & ***\\
    \multicolumn{5}{l}{\textit{Configuration $\times$ dataset}}\\
    $\hat{\beta}_{10}$ (Random$\times$FMNIST) & $-$.099 & $-$3.74 & $<.001$ & ***\\
    $\hat{\beta}_{11}$ ($-$Recurrence$\times$FMNIST) & $-$.086 & $-$3.15 & $.002$ & **\\
    $\hat{\beta}_{12}$ (Frozen$\times$FMNIST) & $-$.267 & $-$9.47 & $<.001$ & ***\\
    $\hat{\beta}_{13}$ ($-$Inhibition$\times$FMNIST) & .174 & 6.61 & $<.001$ & ***\\
    $\hat{\beta}_{14}$ (Triplet$\times$FMNIST) & $-$.109 & $-$4.04 & $<.001$ & ***\\
    $\hat{\beta}_{15}$ ($+$iSTDP$\times$FMNIST) & $-$.060 & $-$2.22 & $.026$ & *\\
    $\hat{\beta}_{16}$ (Random$\times$KMNIST) & $-$.083 & $-$3.22 & $.001$ & **\\
    $\hat{\beta}_{17}$ ($-$Recurrence$\times$KMNIST) & $-$.051 & $-$1.92 & $.054$ & \\
    $\hat{\beta}_{18}$ (Frozen$\times$KMNIST) & $-$.085 & $-$3.11 & $.002$ & **\\
    $\hat{\beta}_{19}$ ($-$Inhibition$\times$KMNIST) & .146 & 5.78 & $<.001$ & ***\\
    $\hat{\beta}_{20}$ (Triplet$\times$KMNIST) & .105 & 3.99 & $<.001$ & ***\\
    $\hat{\beta}_{21}$ ($+$iSTDP$\times$KMNIST) & $-$.053 & $-$2.04 & $.042$ & *\\
    $\hat{\beta}_{22}$ (Random$\times$notMNIST) & $-$.173 & $-$4.28 & $<.001$ & ***\\
    $\hat{\beta}_{23}$ ($-$Recurrence$\times$notMNIST) & $-$.071 & $-$1.70 & $.090$ & \\
    $\hat{\beta}_{24}$ (Frozen$\times$notMNIST) & $-$.046 & $-$1.06 & $.288$ & \\
    $\hat{\beta}_{25}$ ($-$Inhibition$\times$notMNIST) & .142 & 3.47 & $<.001$ & ***\\
    $\hat{\beta}_{26}$ (Triplet$\times$notMNIST) & .223 & 5.16 & $<.001$ & ***\\
    $\hat{\beta}_{27}$ ($+$iSTDP$\times$notMNIST) & $-$.116 & $-$2.82 & $.005$ & **\\
    \midrule
    \multicolumn{5}{l}{\textbf{Dispersion}}\\
    Model & \multicolumn{2}{r}{$\hat{\phi}=2.4\times 10^{5}$} & &\\
    \bottomrule
    \addlinespace[8pt]
    \caption*{Wald $p$-values. Significance: * $p<.05$, ** $p<.01$, *** $p<.001$. The estimated dispersion is large, so the fit is effectively binomial.}\\
\end{longtable}
}

\end{appendices}

\end{document}